\documentclass[11pt]{article}
\usepackage[preprint]{acl}
\usepackage{times}
\usepackage{latexsym}
\usepackage[T1]{fontenc}
\usepackage[utf8]{inputenc}
\usepackage{microtype}
\usepackage{inconsolata}
\usepackage{amsmath,amsfonts,bm}
\usepackage{amssymb}
\usepackage{url}
\usepackage{booktabs}
\usepackage{multirow}
\usepackage{array}
\usepackage{tabularx}
\usepackage{graphicx}
\usepackage{xcolor}
\usepackage{colortbl}
\usepackage{enumitem}
\usepackage{adjustbox}
\newif\ifshowrevisions
\showrevisionsfalse
\DeclareRobustCommand{\revise}[1]{\ifshowrevisions\textcolor{blue}{#1}\else\textcolor{black}{#1}\fi}
\usepackage{tikz}\usetikzlibrary{positioning,arrows.meta}

\title{When Does the Harness Matter for LLM-Driven Discovery?}

\author{Furong Jia\thanks{Work done while interning at IBM/RedHat Harness Engineering.} \\
  Duke University \\
  \texttt{flora.jia@duke.edu}
  \And Xinheng Ding \\
  University of Minnesota \\
  \texttt{ding0499@umn.edu}
  \And 
  Chengrui Qu \\
  California Institute of Technology \\
  \texttt{cqu@caltech.edu}
  \AND 
  Monica Agrawal \\
  Duke University \\
  \texttt{monica.agrawal@duke.edu}
  \And Akash Srivastava \\
  RedHat Harness Engineering  \\
  \texttt{akasriva@redhat.com}
  }

\begin{document}
\maketitle

\begin{abstract}

LLM-driven discovery pairs a language model with a search harness that iteratively generates, executes, and evaluates candidate solutions. New harnesses are usually evaluated on different tasks, models, and budgets, making direct comparisons difficult. We compare eleven harnesses across five tasks in mathematical construction, GPU kernel optimization, and language-model training. The harnesses span search strategies, including independent sampling, greedy refinement, tree search, evolutionary search, and agent-directed search. We benchmark all harnesses with two model backbones and shared evaluators, comparing their performance under two budget dimensions: API cost and the number of evaluated candidates.
Search harnesses outperform independent sampling in most settings, and choosing a harness often matters more than upgrading the model. However, the best-performing harness is a function of both the model and the budget dimension, which are underexplored factors in existing harness comparisons. At equal API cost, some harnesses propose nearly 20 times as many candidates as others, so switching the budget unit alters the top-ranked harness in half of the task--model combinations. Switching the model reverses the order of 41\% of harness pairs and determines whether greedy refinement benefits from having a coding agent, rather than a fixed pipeline, run the loop. Moreover, harnesses with similar scores often reach them with different programs, and repeated runs of one harness follow different search paths. These results call for harness comparisons that span multiple models and budget dimensions and that examine the discovered programs.
\end{abstract}

\section{Introduction}
\label{sec:introduction}

Large language model (LLM)-driven search has emerged as a promising paradigm for mathematical and algorithmic discovery \citep{romera2024funsearch,novikov2025alphaevolve}. In these systems, a harness manages a loop in which an LLM proposes candidate programs, an automated evaluator scores each one, and the scores inform later proposals. Recent work has explored evolutionary search over a population of programs \citep{openevolve2025software, lange2025shinkaevolve, cemri2026adaevolve}, tree search over candidate solutions \citep{jiang2025aide}, staged workflows that divide discovery into phases \citep{lu2024aiscientist,yamada2025aiscientistv2}, and coding agents that either generate each candidate within an evolutionary loop \citep{ishibashi2026effective} or run the search themselves in persistent sessions \citep{karpathy2026autoresearch,qu2026coral}.

However, it remains unclear how much these harness designs matter. On systems-research problems, small models with a stronger harness can outperform published results from larger models \citep{tanveer2026levi}, whereas in mathematical construction and machine-learning competitions, simple sampling baselines can match or exceed complex harnesses \citep{gideoni2026simple}. These conflicting findings may partly reflect differences in evaluation protocols. New harnesses are often evaluated on different tasks, models, and budgets, then compared with previously published results. Some released harnesses also include task-specific hints in their prompts \citep{gideoni2026simple}. Even controlled comparison studies typically standardize only some of these factors (Table~\ref{tab:coverage}). For example, budgets may be matched only by candidate counts or wall-clock time, leaving API costs unequal when harnesses make different numbers of model calls per candidate.

Therefore, we present a controlled comparison of eleven harnesses on five tasks in mathematical construction, GPU kernel optimization, and language-model training. These harnesses consist of an independent-sampling baseline and ten search harnesses that implement four search strategies: greedy refinement, tree search, evolutionary search, and agent-directed search. By contrast, prior comparisons in Table~\ref{tab:coverage} cover only part of these strategies. All harnesses share task specifications, initial programs, and evaluators, run with Claude Opus 4.6 and Sonnet 4.5, and are compared under two budget dimensions: API cost and number of candidates. We also compare two implementations of the AutoResearch greedy-refinement loop \citep{karpathy2026autoresearch}, one controlled by fixed harness code and the other by a coding agent. This comparison helps isolate the effect of who controls the search loop. 
We organize the results around five questions:

\begin{enumerate}[leftmargin=*,nosep]
    \item \textbf{How much does the harness matter?} (\S\ref{sec:results-simple}) Search harnesses outperform independent sampling in 78 of 100 harness--task--model combinations, and choosing a harness often matters more than upgrading the model. Even harnesses with the same search strategy can rank far apart.
    \item \textbf{Does the choice of budget dimension matter?} (\S\ref{sec:results-budget}) Harnesses evaluate 39 to 769 candidates for the same API cost, and matching candidate counts instead of API cost changes the top-ranked harness in half of the task--model combinations.
    \item \textbf{Are harness rankings consistent across models?} (\S\ref{sec:results-model}) On most tasks, Opus 4.6 writes better but fewer candidates within the same API budget, and switching models reverses the order of 41\% of harness pairs.
    \item \textbf{Does it matter who runs the loop?} (\S\ref{sec:coding-agent}) It depends on the model: running the AutoResearch loop with a coding agent instead of fixed harness code improves results on all five tasks with Opus 4.6 but on only one with Sonnet 4.5.
    \item \textbf{Do similar scores mean similar programs?} (\S\ref{sec:results-mechanism}) Harnesses with similar scores often reach them with different programs, and repeated runs of the same configuration follow different search paths.
\end{enumerate}

\noindent Overall, harness rankings depend on the budget dimension and the model, largely because harnesses differ in API cost per candidate. At a fixed API budget, this cost sets how many candidates a harness can evaluate, while the model backbone determines the cost and quality of each candidate. The same dependence may explain the diverging conclusions of earlier studies. We call for comparisons that span several models, report both budget dimensions, and examine the programs found, and we will release our harness adapters, task evaluators, and cost-accounting infrastructure to support them.

\section{Related Work}
\label{sec:related-work}

\begin{table*}[t]
\centering
\footnotesize
\newcommand{\covyes}{\ensuremath{\checkmark}}
\newcommand{\covno}{\ensuremath{\times}}
\newcommand{\covhead}[2]{{\fontsize{8}{9}\selectfont\shortstack{#1\\#2}}}
\setlength{\tabcolsep}{1.5pt}
\renewcommand{\arraystretch}{1.15}
\begin{tabularx}{\textwidth}{@{}
 >{\raggedright\arraybackslash}X
 >{\centering\arraybackslash}p{0.097\textwidth}
 >{\centering\arraybackslash}p{0.078\textwidth}
 >{\centering\arraybackslash}p{0.050\textwidth}
 >{\centering\arraybackslash}p{0.101\textwidth}
 >{\centering\arraybackslash}p{0.068\textwidth}
 *{2}{>{\centering\arraybackslash}p{0.066\textwidth}}
 *{3}{>{\centering\arraybackslash}p{0.063\textwidth}}@{}}
\toprule
 & \multicolumn{5}{c}{\textbf{Search strategy}} & \multicolumn{2}{c}{\textbf{Orchestration}} & \multicolumn{2}{c}{\textbf{Budget}} & \textbf{Model} \\
\cmidrule(lr){2-6}\cmidrule(lr){7-8}\cmidrule(lr){9-10}\cmidrule(l){11-11}
\textbf{Study} & \covhead{Independent}{sampling} & \covhead{Greedy}{refinement} & \covhead{Tree}{search} & \covhead{Evolutionary}{search} & \covhead{Agent-}{directed} & \covhead{Fixed}{pipeline} & \covhead{Coding}{agents} & \covhead{Matched}{candidates} & \covhead{Matched}{cost} & \covhead{Shared}{models} \\
\midrule
\citet{gupta2026harness} & \covno & \covyes & \covyes & \covyes & \covno & \covyes & \covno & \covyes & \covno & \covyes \\
FML-bench \citep{zou2026fmlbench} & \covno & \covyes & \covyes & \covyes & \covno & \covyes & \covno & \covyes & \covno & \covno \\
AIRA \citep{toledo2025aira} & \covno & \covno & \covyes & \covyes & \covno & \covyes & \covno & \covno & \covno & \covyes \\
Simple Baselines \citep{gideoni2026simple} & \covyes & \covno & \covyes & \covyes & \covno & \covyes & \covno & \covyes\textsuperscript{*} & \covyes\textsuperscript{*} & \covno \\
Heuresis \citep{antoniades2026heuresis} & \covno & \covno & \covno & \covyes & \covno & \covyes & \covno & \covyes & \covno & \covno \\
CORAL \citep{qu2026coral} & \covno & \covno & \covno & \covyes & \covyes & \covyes & \covyes & \covno & \covno & \covno \\
Vesper \citep{ishibashi2026effective} & \covno & \covno & \covno & \covyes & \covno & \covyes & \covno & \covno & \covyes\textsuperscript{*} & \covyes \\
LEVI \citep{tanveer2026levi} & \covno & \covno & \covno & \covyes & \covno & \covyes & \covno & \covyes\textsuperscript{*} & \covno & \covno \\
\midrule
\textbf{This study} & \covyes & \covyes & \covyes & \covyes & \covyes & \covyes & \covyes & \covyes & \covyes & \covyes \\
\bottomrule
\end{tabularx}
\caption{Each row is a study that compares harnesses on shared tasks. A \covyes{} marks a search strategy or orchestration type used by at least one compared harness (Section~\ref{sec:preliminaries}), or a control the comparison applies; * marks a control applied in only some experiments. Shared models require every harness to run with the same two or more models.}
\vspace{-15pt}
\label{tab:coverage}
\end{table*}

\paragraph{Search strategies.}
In LLM-driven discovery, the search strategy of a harness decides which earlier candidates each new proposal builds on. Most systems implement this loop as evolutionary search over a population of evaluated programs. FunSearch and AlphaEvolve established the approach \citep{romera2024funsearch,novikov2025alphaevolve}, and later frameworks have refined parent selection and diversity \citep{lange2025shinkaevolve,assumpcao2025codeevolve,tanveer2026levi}, adaptive exploration \citep{cemri2026adaevolve}, and reflection on execution traces \citep{agrawal2025gepa}. A parallel line of work, developed mainly for machine-learning engineering, organizes candidates as a tree and expands nodes by an explicit policy \citep{jiang2025aide,toledo2025aira}, or divides a research project into a staged workflow \citep{lu2024aiscientist}, whose successor adds tree search inside each experimental stage \citep{yamada2025aiscientistv2}. New systems are mostly compared with earlier systems of the same kind, often through previously reported scores (Figure~\ref{fig:motivation-comparison-coverage}).

\paragraph{Orchestration.}
Orchestration determines who runs the search loop. The systems above run as fixed pipelines, in which the harness code issues every model call and applies the selection rule. Recent systems instead hand the loop to coding agents that act with their own tools and context. AutoResearch has a single agent follow a greedy edit--evaluate--keep loop specified in a markdown file \citep{karpathy2026autoresearch}, and CORAL and AutoScientists coordinate several persistent agents \citep{qu2026coral,gao2026autoscientists}. Others keep a fixed loop but generate candidates in a coding-agent session \citep{ishibashi2026effective, antoniades2026heuresis}. Who runs the loop can change independently of the search strategy, which we exploit in Section~\ref{sec:coding-agent}.

\paragraph{Controlled comparisons of discovery harnesses.}
Most comparisons in Table~\ref{tab:coverage} run every harness as a fixed pipeline \citep{zou2026fmlbench,toledo2025aira,gideoni2026simple}. The only one that compares an agent-run loop with fixed pipelines, CORAL \citep{qu2026coral}, also changes the search strategy from evolutionary to agent-directed search, leaving the two effects confounded. Meanwhile, budgets are matched in candidate or rollout counts \citep{zou2026fmlbench,antoniades2026heuresis,gupta2026harness}, wall-clock time \citep{toledo2025aira,qu2026coral}, or, in some experiments, API cost \citep{ishibashi2026effective}, and the dimension can differ across domains within one study \citep{gideoni2026simple}. Most studies also use a single model or compare against published results built on different model backbones, and five of the eight cover a single domain, either mathematical construction \citep{gupta2026harness,ishibashi2026effective} or machine-learning research \citep{zou2026fmlbench,toledo2025aira,antoniades2026heuresis} (Figure~\ref{fig:motivation-comparison-coverage}). Closest to our work, \citet{gupta2026harness} ablate the components of an evolutionary and a tree-search harness with four open-weight models on three mathematical tasks and find that the best harness varies across model--problem pairs. Their comparison holds the budget at matched rollouts and the orchestration at fixed pipelines, two of the choices that we find change rankings. Studies of coding-agent harnesses outside discovery likewise find that the value of planning, context management, and the action interface depends on the model and the task \citep{fan2026empirical,hu2026beyond}, but they measure task success rather than the best score a search reaches within a budget.

\section{Experimental Setup}
\label{sec:setup}
 
\subsection{Harnesses and Models}
\label{sec:preliminaries}
\label{sec:workflow-labels}
\label{sec:design}
 
We compare eleven harnesses in Table~\ref{tab:results-common60} and describe each along the two axes of Table~\ref{tab:coverage}.
 
\paragraph{Search strategy.}
The \emph{search strategy} is the rule that decides which earlier candidates the model conditions on when it proposes a new one. 
\emph{Independent sampling} generates each proposal independently of earlier candidates, as in Best-of-$N$~\citep{gideoni2026simple}, which serves as our baseline.
We call the other ten search harnesses.
\emph{Greedy refinement} conditions only on the best program found so far, as in AutoResearch~\citep{karpathy2026autoresearch}. We run two implementations of it: FML, the fixed pipeline from FML-bench~\citep{zou2026fmlbench}, and CLI, a Claude Code session that follows the AutoResearch workflow.
\emph{Tree search} organizes candidates as a tree and selects which node to expand next by an explicit policy, as in AIDE~\citep{jiang2025aide} and AI Scientist v2~\citep{yamada2025aiscientistv2}.
\emph{Evolutionary search} conditions each proposal on parents drawn from a population of earlier candidates, either at random from the previous generation, as in sequential conditioned sampling (SCS;~\citealp{gideoni2026simple}), or by fitness and diversity, as in OpenEvolve~\citep{openevolve2025software}, ShinkaEvolve~\citep{lange2025shinkaevolve}, AdaEvolve~\citep{cemri2026adaevolve}, and GEPA~\citep{agrawal2025gepa}.
In \emph{agent-directed search}, the agent itself decides which earlier candidates to build on, as in AutoScientists~\citep{gao2026autoscientists}. CLI is also run by an agent, but its instructions prescribe greedy refinement.
 
\paragraph{Orchestration.}
The \emph{orchestration} determines who decides each step of the loop. 
In a \emph{fixed pipeline}, harness code issues the model calls and applies the selection rule, as in Best-of-$N$, FML, AIDE, the five evolutionary harnesses, and AI Scientist v2, which divides its pipeline into stages with separate objectives and budgets.
In CLI, a single \emph{coding agent} session runs the loop itself, deciding what to edit, evaluate, and keep, and AutoScientists is a \emph{multi-agent} harness that coordinates several such sessions. FML and CLI thus share a search strategy but differ in orchestration (Section~\ref{sec:coding-agent}).
 
\paragraph{Implementation and models.}
Each harness runs from its reference implementation or a widely used reimplementation, connected to a common task interface, evaluation protocol, and cost ledger. We use the authors’ configuration for each task when available and their default configuration otherwise. Each harness retains its native editing, history management, and prompting mechanisms as part of the evaluated configuration (Appendix~\ref{sec:native-reference-porting}). All harnesses receive the same task specification, and their native prompts contain no additional task-specific hints. Each harness is run with two models, Claude Opus 4.6 and Sonnet 4.5, which serve all text-generation calls in a run, including auxiliary ones.
 
\subsection{Tasks}
\label{sec:tasks}
We evaluate harnesses on five program-optimization tasks: three mathematical construction tasks (circle packing, Heilbronn, and C$_2$) and two GPU tasks (TriMul kernel optimization and nanoGPT training). The tasks are adapted from SkyDiscover \citep{skydiscover2026software}, GPU MODE \citep{gpumode2026trimul}, and AutoResearch \citep{karpathy2026autoresearch}. The tasks vary in their objectives and evaluation costs, enabling us to test whether harness comparisons hold across task types. For a given task, all harnesses start from the same initial program and use the same scoring functions and validity checks (Appendix~\ref{sec:task-implementation}). 

\paragraph{Mathematical construction.}
We consider three mathematical construction tasks, each scored by a task-specific verifier running on a single CPU core. Circle packing requires placing 26 non-overlapping circles within the unit square to maximize the sum of their radii. The convex-region Heilbronn task requires placing 13 points in the plane to maximize the minimum area among the 286 triangles they form, normalized by the area of their convex hull. In the second autocorrelation task (C$_2$), programs construct a nonnegative function $f$, represented by sampled values, to maximize $\|f*f\|_2^2/(\|f*f\|_1\|f*f\|_\infty)$. Each construction certifies a lower bound on the second autocorrelation constant. Programs may perform numerical optimization before returning their constructions, and scores may vary across executions.

\paragraph{GPU tasks.}
The TriMul task requires developing a fast GPU implementation of the outgoing triangle multiplicative update used in AlphaFold-style protein structure models. Each candidate must match a reference implementation within a fixed numerical tolerance across 18 input configurations. Performance is measured by the geometric mean of execution latencies across seven timing configurations, with lower values indicating better performance. Each evaluation runs on a single H100 GPU, and measured latencies may vary due to timing noise.

The nanoGPT task, adapted from the single-GPU nanochat training script in AutoResearch~\citep{karpathy2026autoresearch}, requires developing a training script for a small GPT-style language model. Programs may modify the model architecture, optimizer, and training procedure. Each candidate trains a model for 300 seconds on fixed training data. Performance is measured by bits per byte (BPB) on a fixed validation set using a single H100 GPU, with lower values indicating better performance.

Each evaluator converts the raw objective into a score that harnesses maximize: the mathematical tasks divide it by a fixed reference constant, TriMul uses a scaled inverse of latency, and nanoGPT uses negative BPB (Appendix~\ref{sec:task-implementation}). We report raw objectives throughout.
 
\begin{table*}[t]
\definecolor{commonSixtyOpus}{HTML}{315F80}
\definecolor{commonSixtySonnet}{HTML}{9A6038}
\newcommand{\commonSixtyShade}[1]{\cellcolor{black!9}#1}
\newcommand{\commonSixtyStrategy}[1]{\parbox[c]{50pt}{\raggedright #1}}
\newcommand{\commonSixtyTask}[1]{\multicolumn{1}{c}{#1}}
\newcommand{\commonSixtyMetric}[1]{\multicolumn{1}{c}{\scriptsize #1}}
\centering
\small
\setlength{\tabcolsep}{4pt}
\renewcommand{\arraystretch}{1.05}
\begin{adjustbox}{max width=\linewidth}
\begin{tabular}{lllrrrrr}
\toprule
 & & & \multicolumn{3}{c}{Mathematical construction} & \multicolumn{2}{c}{GPU tasks} \\
\cmidrule(lr){4-6}\cmidrule(lr){7-8}
 & & & \commonSixtyTask{Circle packing} & \commonSixtyTask{Heilbronn} & \commonSixtyTask{C$_2$} & \commonSixtyTask{TriMul} & \commonSixtyTask{nanoGPT} \\
Search strategy & Harness & Orchestration & \commonSixtyMetric{sum of radii $\uparrow$} & \commonSixtyMetric{area ratio $\uparrow$} & \commonSixtyMetric{lower bound $\uparrow$} & \commonSixtyMetric{latency ($\mu$s) $\downarrow$} & \commonSixtyMetric{BPB $\downarrow$} \\
\midrule
\rowcolor{commonSixtyOpus!13}\multicolumn{8}{c}{\rule[-2pt]{0pt}{11pt}\color{commonSixtyOpus}\textbf{Opus 4.6}} \\
\commonSixtyStrategy{Independent sampling} & Best-of-$N$ & Fixed pipeline & 2.624663 & 0.027913 & 0.8811 & 4673 & 1.0073 \\
\cmidrule{1-8}
\multirow{2}{*}{\commonSixtyStrategy{Greedy refinement}} & AutoResearch FML & Fixed pipeline & \commonSixtyShade{2.633776} & \commonSixtyShade{0.030750} & 0.8794 & \commonSixtyShade{1667} & \commonSixtyShade{0.9884} \\
 & AutoResearch CLI & Coding agent & \commonSixtyShade{\textbf{2.635983}} & \commonSixtyShade{\textbf{0.030937}} & \commonSixtyShade{\textbf{0.9367}} & \commonSixtyShade{1290} & \commonSixtyShade{\textbf{0.9819}} \\
\cmidrule{1-8}
\multirow{2}{*}{\commonSixtyStrategy{Tree search}} & AIDE & Fixed pipeline & \commonSixtyShade{2.626965} & \commonSixtyShade{0.030553} & 0.8735 & \commonSixtyShade{2142} & \commonSixtyShade{0.9861} \\
 & AI Scientist v2 & Fixed pipeline & \commonSixtyShade{\textbf{2.635983}} & \commonSixtyShade{0.030885} & \commonSixtyShade{0.9014} & \commonSixtyShade{3400} & \commonSixtyShade{1.0065} \\
\cmidrule{1-8}
\multirow{5}{*}{\commonSixtyStrategy{Evolutionary search}} & SCS & Fixed pipeline & 2.616361 & \commonSixtyShade{0.028530} & \commonSixtyShade{0.8935} & \commonSixtyShade{3723} & \commonSixtyShade{0.9895} \\
 & OpenEvolve & Fixed pipeline & \commonSixtyShade{2.635716} & \commonSixtyShade{0.028669} & \commonSixtyShade{0.8934} & \commonSixtyShade{4114} & \commonSixtyShade{0.9912} \\
 & ShinkaEvolve & Fixed pipeline & \commonSixtyShade{\textbf{2.635983}} & \commonSixtyShade{0.030207} & \commonSixtyShade{0.8812} & \commonSixtyShade{2534} & \commonSixtyShade{0.9896} \\
 & AdaEvolve & Fixed pipeline & \commonSixtyShade{\textbf{2.635983}} & \commonSixtyShade{0.030818} & 0.8798 & \commonSixtyShade{2194} & \commonSixtyShade{0.9842} \\
 & GEPA & Fixed pipeline & \commonSixtyShade{\textbf{2.635983}} & \commonSixtyShade{0.029602} & 0.8779 & 5751 & \commonSixtyShade{0.9822} \\
\cmidrule{1-8}
\commonSixtyStrategy{Agent-directed} & AutoScientists & Multi-agent & \commonSixtyShade{\textbf{2.635983}} & \commonSixtyShade{\textbf{0.030937}} & \commonSixtyShade{0.9359} & \commonSixtyShade{\textbf{1138}} & \commonSixtyShade{0.9914} \\
\midrule
\rowcolor{commonSixtySonnet!14}\multicolumn{8}{c}{\rule[-2pt]{0pt}{11pt}\color{commonSixtySonnet}\textbf{Sonnet 4.5}} \\
\commonSixtyStrategy{Independent sampling} & Best-of-$N$ & Fixed pipeline & 2.541421 & 0.026406 & 0.9120 & 6296 & 1.0022 \\
\cmidrule{1-8}
\multirow{2}{*}{\commonSixtyStrategy{Greedy refinement}} & AutoResearch FML & Fixed pipeline & 2.510200 & \commonSixtyShade{0.029276} & \commonSixtyShade{0.9252} & \commonSixtyShade{2761} & \commonSixtyShade{0.9855} \\
 & AutoResearch CLI & Coding agent & 2.516000 & \commonSixtyShade{0.028996} & \commonSixtyShade{0.9211} & 6614 & \commonSixtyShade{0.9936} \\
\cmidrule{1-8}
\multirow{2}{*}{\commonSixtyStrategy{Tree search}} & AIDE & Fixed pipeline & 2.447600 & \commonSixtyShade{0.028727} & \commonSixtyShade{0.9279} & \commonSixtyShade{1814} & \commonSixtyShade{0.9913} \\
 & AI Scientist v2 & Fixed pipeline & \commonSixtyShade{2.559643} & \commonSixtyShade{0.027765} & 0.9119 & 6647 & \commonSixtyShade{0.9930} \\
\cmidrule{1-8}
\multirow{5}{*}{\commonSixtyStrategy{Evolutionary search}} & SCS & Fixed pipeline & 2.384600 & \commonSixtyShade{0.028262} & \commonSixtyShade{0.9159} & \commonSixtyShade{2062} & 1.0084 \\
 & OpenEvolve & Fixed pipeline & 2.493088 & \commonSixtyShade{0.028575} & 0.9023 & \commonSixtyShade{4605} & \commonSixtyShade{0.9895} \\
 & ShinkaEvolve & Fixed pipeline & \commonSixtyShade{\textbf{2.635983}} & \commonSixtyShade{\textbf{0.029831}} & \commonSixtyShade{\textbf{0.9291}} & \commonSixtyShade{2564} & 1.0025 \\
 & AdaEvolve & Fixed pipeline & \commonSixtyShade{\textbf{2.635983}} & \commonSixtyShade{0.028418} & 0.8977 & \commonSixtyShade{2014} & \commonSixtyShade{0.9870} \\
 & GEPA & Fixed pipeline & 2.452246 & \commonSixtyShade{0.028274} & 0.8982 & \commonSixtyShade{\textbf{1761}} & \commonSixtyShade{\textbf{0.9815}} \\
\cmidrule{1-8}
\commonSixtyStrategy{Agent-directed} & AutoScientists & Multi-agent & 2.318887 & \commonSixtyShade{0.027252} & \commonSixtyShade{0.9162} & \commonSixtyShade{6257} & 1.0080 \\
\bottomrule
\end{tabular}
\end{adjustbox}
\caption{Best score of each harness within a \$60 API budget. Each cell is the best of three runs (one run on nanoGPT), and the table covers 286 runs in total. Shaded cells beat Best-of-$N$ with the same model, and bold marks the best score for each task and model, including ties. On circle packing, several harnesses reach the best known value \citep{einsteinarena2026}.}
\label{tab:results-common60}
\label{tab:common60-opus}
\label{tab:common60-sonnet}
\vspace{-13pt}
\end{table*}
 
\subsection{Evaluation Protocol}
\label{sec:protocol}
 
\paragraph{Budget.}
We compare performance under two budget dimensions: API cost and the number of evaluated candidates. API cost is computed from recorded token usage at provider prices, including cache categories \citep{anthropic2026pricing,google2026vertexpricing}, and excludes evaluation compute. The number of candidates counts every program submitted to the evaluator after the initial program, including invalid and repeated ones, and each candidate receives one evaluation. Let $s_i$ be the score of the $i$-th candidate, with $s_i=-\infty$ if it fails the validity checks, and $c_i$ the cumulative API cost when it is produced. The best score of a run at API budget $b$ and candidate budget $k$ is
\begin{align}
V^{\text{API}}(b)&=\max\{s_i: c_i\leq b\},\\
V^{\text{cand}}(k)&=\max\{s_i: i\leq k\}.
\end{align}
We analyze every run up to \$60 of API cost and also report \$20 and \$40 from the same runs.
 
\paragraph{Runs and reporting.} 
Each harness--task--model configuration is run three times on the first four tasks and once on nanoGPT. We report the best of three runs, the outcome a practitioner would keep after rerunning a search. We also check each headline comparison against the mean of three runs (Table~\ref{tab:app-mean-robustness}) and note when conclusions change. To compare two rankings of the same harnesses, such as rankings under different budget dimensions, budget sizes, or models, we count \emph{flipped pairs}: pairs of harnesses that the two rankings place in opposite order.

\paragraph{Program analysis.} 
\label{sec:program_analysis}
To describe what a search finds beyond its score, we label each final program along three task-specific axes (Table~\ref{tab:label-codebook}): representation (e.g., solution parameterization, computational graph, or model architecture), core method (e.g., numerical solver, implementation backend, or training optimizer), and stage structure (how optimization, execution, or training is organized within the program). These labels describe the returned program rather than the harness's search process. In addition, following EvoTrace \citep{pelleriti2026evolve}, we label each improvement with nine edit categories from its taxonomy, such as hyperparameter tuning or an architectural change, relative to the program it improves on. Labels are assigned by Claude Opus 4.6 and Sonnet 4.6 from source code, blind to the harness, backbone model, score, and seed (details in Appendix~\ref{sec:app-labels}).

\section{Results}
\label{sec:results}
 
Table~\ref{tab:results-common60} reports the best score of each harness within a \$60 API budget (individual runs appear in Tables~\ref{tab:results-seeds} and~\ref{tab:results-seeds:gpu}). 
We first ask whether the choice of harness matters at all relative to independent sampling and to upgrading the model (\S\ref{sec:results-simple}). We then examine three experimental controls that prior studies set inconsistently: the budget dimension (\S\ref{sec:results-budget}), the model backbone (\S\ref{sec:results-model}), and whether fixed code or coding agents orchestrate the loop (\S\ref{sec:coding-agent}). All three matter for one reason: harnesses differ widely in API cost per candidate, so each control shifts the balance between candidate quality and quantity, and with it the ranking. Finally, we look beyond scores to the programs and search paths behind them (\S\ref{sec:results-reproducibility}).

\begin{figure*}[t]
\centering
\includegraphics[width=0.95\textwidth]{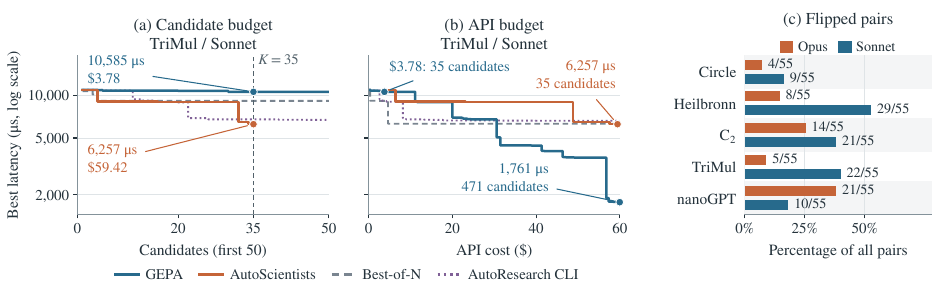}
\caption{Rankings under a candidate budget versus under an API budget. (a, b) Best latency so far of the best run of four harnesses on TriMul with Sonnet, by number of candidates (a) and by API cost (b). GEPA trails AutoScientists after $K=35$ candidates but reaches the lowest latency within \$60 API cost. (c) Number of harness pairs, out of 55, whose orders differ between the ranking after $K$ candidates and the ranking at \$60 API cost.}
\label{fig:results-resources}
\vspace{-10pt}
\end{figure*}
 
\subsection{How Much Does the Harness Matter?}
\label{sec:results-simple}

\paragraph{Search harnesses generally outperform independent sampling.} A search harness outperforms independent sampling when it scores better than Best-of-$N$ with the same model (shaded in Table~\ref{tab:results-common60}). This holds in 78 of the 100 combinations of ten search harnesses, five tasks, and two models. Most of the 22 losses occur in two settings. On C$_2$ (8 losses), independent candidates are already strong, especially with Sonnet. On circle packing with Sonnet (7 losses), search stalls: after \$20, five of the seven losing harnesses gain at most 0.012, whereas Best-of-$N$ still gains 0.041 (Table~\ref{tab:results-stages}). With Opus, nine of the ten harnesses outperform sampling on this task, suggesting that the model and the harness together determine whether refinement moves past a weak program.

\paragraph{Choosing a harness often matters more than upgrading the model.} We compare two effects at a \$60 API cost budget (Table~\ref{tab:framing-choice}): the gain from switching Best-of-$N$ to a search harness with the model fixed, and the gain from switching Sonnet to Opus with the harness fixed, which Section~\ref{sec:results-model} examines in detail. With either model, the median gain from switching harnesses exceeds the median gain from upgrading the model on every task except circle packing. On C$_2$ and nanoGPT, the upgrade even makes Best-of-$N$ worse.

\paragraph{Harnesses within the same search strategy rank far apart.}
On circle packing with Sonnet 4.5, for example, ShinkaEvolve matches the best-known score, whereas OpenEvolve, another evolutionary harness, ranks seventh, below Best-of-$N$. Across all ten task--model combinations, the highest- and lowest-ranked evolutionary harnesses are separated by at least six positions out of eleven. \citet{gupta2026harness} report a related result for 30 variants of one evolutionary and one tree-search test-time training harness, none of which is reliably best across four open-weight models and three mathematical tasks. Our results extend this pattern to independently developed harnesses, frontier models, GPU tasks, and a matched API budget. 
 
\subsection{Does the Choice of Budget Dimension Matter?}
\label{sec:results-budget}

\paragraph{Same API cost produces different numbers of candidates.}
Many prior comparisons (Table~\ref{tab:coverage}) match candidate counts or wall-clock time while allowing API costs to vary. However, harnesses differ by more than an order of magnitude in what they spend per candidate. Within \$60, Best-of-$N$ evaluates 769 candidates per run on average, and 0.7\% of them improve its best score. AutoScientists, whose agents exchange many messages before producing each candidate, evaluates only 39, but 17.8\% of them improve its best score (Table~\ref{tab:framing-behavior}). Matching the number of candidates compares harnesses only by the quality of their candidates, whereas matching cost also charges for what each candidate costs, so a harness that spends little per candidate can offset weaker candidates by evaluating more of them. We therefore rank the same runs in two ways: by the best score a run reaches within \$60, $V^{\mathrm{API}}(60)$, and by the best score it reaches within its first $K$ candidates, $V^{\mathrm{cand}}(K)$. In each task--model combination, we set $K$ to the smallest number of candidates that any run evaluates within \$60, which ranges from 18 to 49 (Appendix~\ref{sec:app-results-resources}). A harness that spends less per candidate reaches the same $K$ after spending only part of the budget.

\paragraph{Rankings change with the budget dimension.} 
On TriMul with Sonnet (Figure~\ref{fig:results-resources}a--b), GEPA trails AutoScientists after $K=35$ candidates (10,585 versus 6,257\,$\mu$s) and ranks seventh of eleven. These 35 candidates, however, cost GEPA \$3.78 and AutoScientists \$59.42. Within \$60 API budget, GEPA reaches 1,761$\mu$s and ranks first across all harnesses (Table~\ref{tab:results-common60}). More generally, the two rankings put a different harness first in five of the ten task--model combinations, or seven when runs are averaged. Of the 550 harness pairs, 143 flip, and every task--model combination has at least one flipped pair (Figure~\ref{fig:results-resources}c). Flips persist when $K$ is set separately for each pair, which compares each pair over a longer part of its search: 57 of the 550 pairs still flip, with at least one in every task--model combination (Appendix~\ref{sec:app-results-resources}).

\paragraph{Most rankings stabilize early on the mathematical tasks but keep changing on GPU tasks.} 
We also ask whether rankings change with the size of the API budget. \citet{gupta2026harness} find that early results predict final ones. Under an API budget, this holds on the mathematical tasks, the only type of task they study, but not on the GPU tasks. In every mathematical task--model combination, the harness that leads at \$20 still leads at \$60, as the runs gain little late in the search: the last \$20 contributes on average 0.8\% of a run's gain on circle packing, 1.7\% on Heilbronn, and 3.9\% on C$_2$. On the GPU tasks, progress continues late: the last \$20 contributes 7.8\% on TriMul and 8.0\% on nanoGPT, and the leader at \$20 never leads at \$60. Overall, tripling the API budget flips 68 of the 550 pairs (12\%), most of them on the GPU tasks (Appendix~\ref{sec:app-framing}).
 
\subsection{Are Harness Rankings Consistent across Models?}
\label{sec:results-model}
 
\begin{figure}[t]
\centering
\includegraphics[width=\columnwidth]{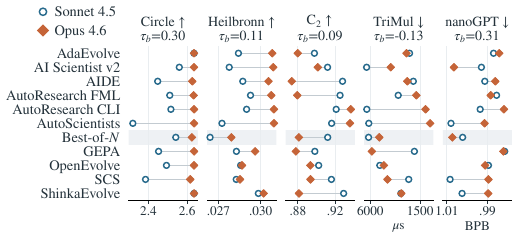}
\caption{Score of each harness with Sonnet 4.5 and Opus 4.6 at \$60. Rightward is better, TriMul latency is on a logarithmic scale, and the shaded row marks Best-of-$N$. $\tau_b$ is Kendall's rank correlation between the two rankings (1 for identical and 0 for unrelated orders).}
\label{fig:results-model}
\vspace{-10pt}
\end{figure}

\paragraph{Rankings change with the model.} Between Opus 4.6 and Sonnet 4.5, 112 of the 275 harness pairs (41\%) flip at \$60. Because two unrelated rankings flip about half of the pairs, the ranking under one model says little about the ranking under the other. These reversals are more than run-to-run noise. On the four tasks with three runs, 29 pairs are clearly separated under both models, with every run of one harness outperforming every run of the other, and 8 of these 29 reverse their order between models (Appendix~\ref{sec:app-results-backbone}). On TriMul, where 31 of 55 pairs reverse, the two rankings are even negatively correlated (Figure~\ref{fig:results-model}).
Opus 4.6 scores higher than Sonnet 4.5 in 35 of the 55 harness--task combinations, but it lifts some harnesses far more than others. Only CLI and AutoScientists, the two harnesses in which a coding agent runs the loop, improve with Opus on all five tasks, whereas every other harness improves on at most three, and GEPA and AdaEvolve on only two. GEPA, for example, is the best harness on TriMul with Sonnet and the worst with Opus. How much Opus helps also depends on the task: it improves every harness on Heilbronn, but on C$_2$ only CLI and AutoScientists. 
 
\paragraph{A stronger model writes better candidates but fewer of them within a fixed API budget.} 
Within \$60, the same harness using Opus evaluates far fewer candidates than with Sonnet. For example, AutoResearch FML evaluates 90 candidates on circle packing with Opus against 628 with Sonnet (Table~\ref{tab:results-implementation-comparison}), yet scores higher with Opus. To separate how much each model gains per candidate from how many candidates the budget allows, we compare the models after the same number of candidates, the smaller of the two models’ $K$ values from Section~\ref{sec:results-budget} (Appendix~\ref{sec:app-results-backbone}). At this count, Opus leads for all eleven harnesses on circle packing and for ten of eleven on Heilbronn and TriMul, whereas Sonnet leads for eight of eleven on C$_2$. Opus thus gains more per candidate on circle packing, Heilbronn, and TriMul, and Sonnet on C$_2$. On circle packing and Heilbronn, Opus keeps this lead at \$60 despite Sonnet’s extra candidates, staying ahead or tied for every harness. On TriMul, however, Sonnet’s extra candidates reverse the lead: four harnesses score better with Sonnet at \$60, and three of these four score worse with Sonnet at an equal number of candidates. This mirrors Section~\ref{sec:results-budget}: a few strong candidates suffice where progress stops early, whereas more candidates help where it continues late. Harness rankings can change across models because the model affects both candidate quality and the number of candidates the API budget allows.
 
\paragraph{The same harness with different models writes different programs.} 
We pair each Opus run with the Sonnet run of the same harness and seed, giving 33 pairs per task, and compare their final programs on the three solution labels of Section~\ref{sec:program_analysis}. The two programs of a pair share all three labels in only 11 of 33 pairs on circle packing, 19 on Heilbronn, and 7 on C$_2$ and TriMul, even when any shared alternative label counts as agreement. On C$_2$, 30 of 33 Sonnet programs but only 10 of 33 Opus programs use gradient optimization as their core method. The Opus programs instead include multistage pipelines. For example, the best CLI run combines Nelder--Mead initialization, restarts, several Adam phases, and L-BFGS-B polishing. With Opus, the two agent-run harnesses produce the two best C$_2$ results. The lead of CLI on C$_2$ under Opus thus depends on a kind of program that Sonnet rarely writes, which helps explain why a harness’s advantage can change with the model.

\subsection{Does It Matter Who Runs the Loop?}
\label{sec:coding-agent}

Section~\ref{sec:results-model} found that only the two agent-run harnesses improve with Opus on every task. Because they also differ from the rest in search strategy, we compare two harnesses that share a strategy but differ in who runs the loop.
AutoResearch FML and CLI both greedily refine the best program: they edit it, evaluate the edit, and keep it only if the score improves. FML runs this loop as a fixed pipeline, while CLI receives the same loop as instructions in a Claude Code session and carries it out itself, which also changes editing and context management (Appendix~\ref{sec:native-reference-porting}). CLI largely follows these instructions: among large improvements (those adding at least 10\% of a run’s total gain), CLI builds on an older program instead of the current best in 3 of 41 cases, and FML in none of 61 (Appendix~\ref{sec:app-results-budget}).

\paragraph{Handing the loop to an agent helps with Opus and hurts with Sonnet.} At \$60, CLI outperforms FML on all five tasks with Opus but only on circle packing with Sonnet, and on none with Sonnet when runs are averaged (Appendix~\ref{sec:app-results-implementation}). On C$_2$, for example, CLI leads FML by 0.057 with Opus (0.9367 against 0.8794) but trails it by 0.004 with Sonnet (0.9211 against 0.9252). In nine of the ten task--model combinations, the \$60 ordering also holds at an equal number of candidates (Table~\ref{tab:results-implementation-comparison}), so in these cases the gap comes from the candidates each harness produces rather than from how many it evaluates. The exception is TriMul with Sonnet, where CLI leads after 101 candidates, and FML overtakes it only by evaluating about six times as many candidates within \$60 (653 against 106).

\paragraph{With Opus, CLI makes more model calls per candidate and keeps improving.} In FML, harness code decides when to call the model, and the number of model calls per candidate is about the same for both models. In CLI, the agent decides how many model calls to make before it submits a candidate for evaluation, and on C$_2$ it makes a median of 6.48 with Opus and only 2.13 with Sonnet (Appendix~\ref{sec:app-results-implementation}). On the mathematical tasks, both harnesses evaluate more candidates with Sonnet because it is cheaper, but the change is much larger for CLI. FML evaluates 3 to 7 times as many candidates with Sonnet as with Opus, a change due to price and output length, whereas CLI evaluates 8 to 20 times as many (Table~\ref{tab:results-implementation-comparison}). With Opus, the extra model calls come with continued progress. Between \$20 and \$60, CLI lowers its TriMul latency from 3127 to 1290\,$\mu$s and raises its C$_2$ score from 0.9302 to 0.9367. With Sonnet, CLI makes almost no progress after \$20 on the mathematical tasks despite evaluating many more candidates, while FML still improves on all three (Table~\ref{tab:results-stages}).

\subsection{Do Similar Scores Mean Similar Programs?}
\label{sec:results-mechanism}
\label{sec:results-reproducibility}

So far, we have compared harnesses only by their best scores. We now examine the programs and search paths behind these scores, using the solution and edit labels described in Section~\ref{sec:program_analysis}.

\paragraph{Similar scores can come from different programs.}
We pair the best programs of any two harnesses whose best scores under the same model are within 1\% of each other, which gives 61 pairs on circle packing and 38 on C$_2$ across the two models. The two programs differ in at least one of the three solution labels in 56 of the 61 pairs on circle packing and 32 of the 38 on C$_2$ (Appendix~\ref{sec:app-endpoint-semantics}).

\paragraph{Harnesses differ in how they search.}
First, they differ in which earlier program an improvement builds on. Greedy refinement builds on the current best, and FML and CLI almost always build on it for large improvements (Section~\ref{sec:coding-agent}). OpenEvolve and ShinkaEvolve instead keep archives of earlier programs, and in 22 of OpenEvolve's 72 large improvements and 15 of ShinkaEvolve's 64, the parent is an older noninitial program that is no longer the best (Appendix~\ref{sec:app-results-budget}). Second, they differ in how often a candidate improves the best program. Beyond the gap between Best-of-$N$ and AutoScientists noted in Section~\ref{sec:results-budget}, the rate differs even between the two implementations of greedy refinement, at 4.3\% of candidates for FML and 11.3\% for CLI averaged over tasks and both models (Table~\ref{tab:framing-behavior}). Across harnesses, the edit labels also show what these improvements change. On nanoGPT, 83.0\% of improvements involve hyperparameter tuning, and these improvements account for 92.0\% of the total gain (Appendix~\ref{sec:app-results-budget}). In one GEPA run with Sonnet, for example, a single revision halves the effective batch size and lowers four learning rates, and BPB improves from 1.00775 to 0.99245 (Table~\ref{tab:results-source-changes}).

\paragraph{Variation across repeated runs reflects different search paths.}
Repeated runs of the same configuration can reach markedly different results, often enough to change which harness leads (Appendix~\ref{sec:app-results-reliability}). To see whether these runs also search differently, we compare their search paths on Heilbronn, C$_2$, and TriMul. For each run, we compute how often each edit category of Section~\ref{sec:program_analysis} appears among its improvements and compare two runs by the weighted Jaccard similarity of these frequency vectors, which is 1 when both make the same mix of edits (Appendix~\ref{sec:app-paths}). Runs of the same configuration reach a similarity of 0.69, 0.69, and 0.60 on the three tasks, compared with 0.60, 0.49, and 0.48 between runs of the same harness under the two models. Runs diverge in both their search paths and final scores, with even greater differences in search paths across models.

\section{Discussion and Conclusion}
\label{sec:discussion}
The best harness for LLM-driven discovery depends on the model, task, and budget dimension, largely because harnesses trade candidate quality against quantity differently. A stronger model shifts most harnesses toward fewer, usually better candidates, which suffices where progress stops early but gives up the volume that helps where it continues late. A coding agent sets this trade-off itself, investing more in each candidate with Opus than with Sonnet, and the investment pays off only with the stronger model.

How much of the search loop to delegate to the model is therefore a design dimension separate from the search strategy. Because only the agent-run harnesses improved on every task with Opus, delegation may become more attractive as models improve, although this should be tested for each model rather than assumed. The results also bear on how budgets are set: cost matching suits settings where model calls dominate spending, and candidate matching suits settings where each evaluation is expensive, such as GPU training, so reporting both describes a harness more fully. Similarly, allocation schemes that prune weak runs early \citep{gupta2026harness} may discard eventual winners on tasks where progress continues late, as on our GPU tasks.

Finally, in LLM-driven algorithmic and coding discovery, the program itself is the result, and similar scores often come from different programs. Comparisons that include an independent-sampling baseline, report both budget dimensions, use several models and runs, and examine the programs found would help establish when harness advantages hold and how their discovered solutions differ.

\section*{Limitations}

Our study covers five tasks spanning mathematical construction, GPU kernel optimization, and language-model training, with two Claude models. Extending the comparison to other model families, such as GPT models and open-weight models like DeepSeek and Qwen, and to other coding agents, such as Codex, would show how far our observations generalize and help identify which model capabilities determine how much of the search a harness should delegate. Further domains, such as systems or machine-learning engineering, would test the findings beyond the three domains we cover. Our comparisons also stop at \$60: the leader on each mathematical task was already fixed by \$20, but rankings on the GPU tasks were still changing (Section~\ref{sec:results-budget}), so larger budgets may change them further. We run each harness with its authors’ configuration for the task, or their default otherwise, without performing task-specific tuning of harness-level hyperparameters. Tuning consumes runs and API budget, and harnesses differ in how much they need, so a fair comparison would have to charge tuning to each harness’s budget. Our results therefore describe these configurations without task-specific harness tuning, and performance after such tuning is a separate question. Ablations that vary individual components, such as the selection rule, context management, or editing tools, while holding the rest of a harness fixed would complement these comparisons by attributing differences to specific design choices.

\section*{AI Use Statement}
We used AI in several parts of this study. First, we conducted experiments over different harnesses with underlying models using Claude Opus 4.6 and Sonnet 4.5 to generate candidate programs. Second, coding agents, including Claude Code and Codex, were used to help develop the harness adapters, task evaluators, and cost-accounting infrastructure, and to launch and monitor experiments. Third, we used Claude Opus 4.6 and Sonnet 4.6 to assign the solution and edit labels described in Appendix~\ref{sec:app-labels}. We also used ChatGPT and Claude to edit and polish the writing.

\bibliography{references}
\clearpage
\appendix
\section{Coverage of Prior Work}
\label{sec:motivation-evidence}
\label{sec:coverage-protocols}

\begin{figure*}[tp]
  \centering
  \includegraphics[width=\textwidth]{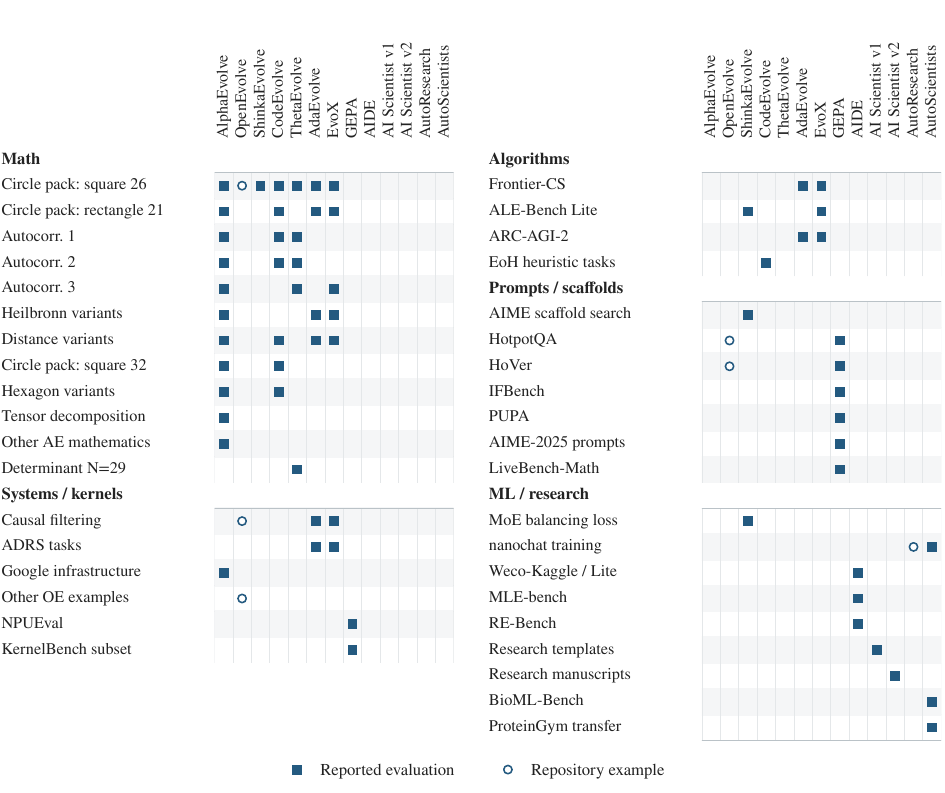}
\caption{\textbf{Task coverage in selected system reports and repositories.} Filled squares denote reported evaluations, including supplemental and preliminary experiments. Open circles denote repository examples. Rows retain the task granularity available in the sources, which may be an individual instance, a benchmark suite, or a broader setting. Systems appear in columns, with task groups arranged across the two panels from left to right. Blank cells indicate no qualifying evidence in the selected sources. Appendix~\ref{sec:motivation-evidence} describes the corpus and domain definitions.}
  \label{fig:motivation-task-coverage}
\end{figure*}

\begin{figure*}[tp]
  \centering
  \includegraphics[width=\textwidth]{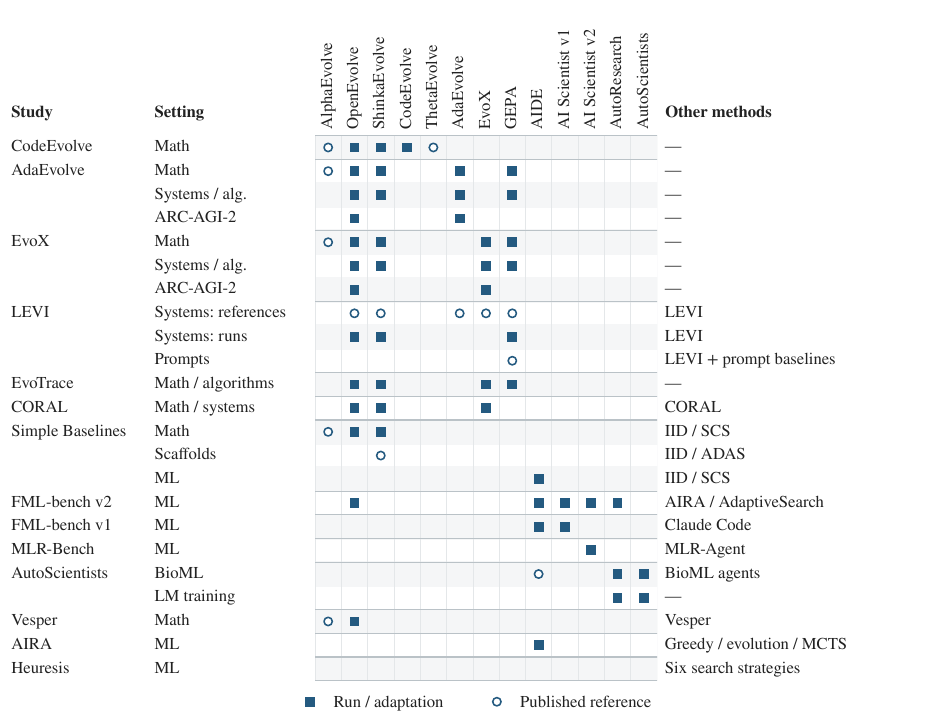}
\caption{\textbf{Existing comparisons cover different subsets of methods and settings.} Filled squares denote runs or adaptations within a study. Open circles denote imported published results. Rows distinguish task-specific comparison blocks, including the mathematical, scaffold, and machine-learning experiments in Simple Baselines. Blank cells indicate no qualifying comparison in the selected sources. The rightmost column lists additional methods outside the displayed columns. Names and strategy counts in this column follow the source studies; Table~\ref{tab:coverage} maps their configurations to the categories in Section~\ref{sec:preliminaries} and summarizes the comparison controls, defined in Appendix~\ref{sec:coverage-protocols}.}
  \label{fig:motivation-comparison-coverage}
\end{figure*}

This appendix defines the evidence and comparison controls used in Table~\ref{tab:coverage} and Figures~\ref{fig:motivation-task-coverage} and~\ref{fig:motivation-comparison-coverage}. The sources are the selected discovery systems and comparative studies discussed in Section~\ref{sec:related-work}. The corpus includes primary system reports, repository examples, and studies of search strategies, harness architectures, and model allocation. The task matrix distinguishes reported evaluations, including supplemental and preliminary experiments, from repository examples. The comparison matrix distinguishes runs performed within a study, including adaptations, from imported published results. Task-matrix rows represent individual instances, suites, or grouped settings. Blank cells indicate that no qualifying evidence is encoded in the selected sources. Detailed source records and inclusion criteria will accompany the code release.

Table~\ref{tab:coverage} further characterizes the designs and controls used in these comparisons. Search-strategy and orchestration columns follow Section~\ref{sec:preliminaries}. A check mark means that at least one harness compared on shared tasks uses that category. Search strategy describes the prescribed rule for selecting earlier candidates; orchestration describes who controls the search loop. Calling a coding agent to produce a candidate does not by itself establish coding-agent orchestration. \emph{Shared models} indicates that every compared harness is run with the same models, and with at least two of them. Matched candidate number and matched API cost denote cross-harness comparisons at a common number of evaluated candidates and at common API expenditure, respectively. An asterisk restricts coverage to selected configurations or task blocks. Categories and controls within a row can come from different comparison blocks; their presence does not imply that they are crossed jointly.

\paragraph{Search strategy.}
We classify reported configurations by their mechanisms rather than their names. Initial drafts or independent ideas within an iterative workflow do not establish a standalone independent-sampling comparison, and parent pointers or a plotted lineage alone do not establish tree search. In \citet{gupta2026harness}, Sequential BoN is greedy refinement of the best-so-far program; OpenEvolve-style and UCT/PUCT configurations provide evolutionary and tree-search coverage. In FML-bench, AutoResearch provides greedy refinement, OpenEvolve provides evolutionary search, and AIDE, AIRA (MCTS), and AI Scientist v2 provide tree search. In the AIRA study, both MCTS and the AIDE-style ``Greedy'' configurations select nodes in a solution tree, including failed nodes for debugging (Sections 2.3 and 4.2 of \citealp{toledo2025aira}); we group these with tree search, consistently with our classification of AIDE. AIRA's population-based configuration provides evolutionary coverage. Simple Baselines contributes independent sampling through IID random sampling and evolutionary search through SCS; its AIDE comparison adds tree search on machine-learning tasks. Heuresis's ``Greedy'' configuration supplies the top-$K$ prior runs as parents ($K=5$ in Appendix A.3.1 of \citealp{antoniades2026heuresis}), so it falls under population-based evolutionary search rather than our single-best-program greedy refinement. Its other archive and island strategies also provide evolutionary coverage. CORAL's autonomous configurations provide agent-directed search, while its fixed evolutionary baselines provide evolutionary coverage. Vesper and LEVI compare population-based evolutionary harnesses.

\paragraph{Orchestration.}
Following Section~\ref{sec:preliminaries}, Table~\ref{tab:coverage} distinguishes fixed pipelines from loops controlled by coding agents; the latter includes both single-agent and multi-agent systems. A staged workflow remains a fixed pipeline. In the FML-bench controlled study, all configurations, including its programmatic AutoResearch adaptation, use fixed pipelines; the earlier FML-bench report runs Claude Code as a coding agent that controls its own loop, with a different model from the other agents. Heuresis and Vesper also use fixed pipelines at the search-loop level: coding agents develop and test candidates, but harness code selects parents and updates the search state. Multiple agent roles or parallel candidate-generation sessions alone do not imply multi-agent orchestration of the search loop. CORAL compares fixed evolutionary baselines with a single coding agent controlling the loop, and separately compares single- and multi-agent configurations.

\paragraph{Comparison controls.}
The distinctions reflect differences in experimental design. FML-bench compares search strategies on machine-learning tasks with one model and a common validation-step allowance. Its additional model experiment varies AutoResearch alone \citep{zou2026fmlbench}. AIRA compares search strategies on machine-learning tasks using two models under common time limits \citep{toledo2025aira}. Vesper crosses two evolutionary harnesses with two models under a token allowance and additionally compares selected configurations at equal API cost \citep{ishibashi2026effective}. Simple Baselines compares sampling and evolutionary search on mathematical tasks at matched API cost and, in a supplementary analysis, at matched numbers of evaluated programs; on agentic scaffolds, methods receive similar but unequal candidate budgets, with ShinkaEvolve results taken from its paper; and its comparison with AIDE on machine-learning tasks uses a common time limit \citep{gideoni2026simple}. \citet{gupta2026harness} runs every configuration with four open-weight models at matched rollout counts on mathematical tasks. Heuresis generates candidates with one model through OpenCode for every search strategy, using other models only for auxiliary judging, and matches 300 executed runs per configuration \citep{antoniades2026heuresis}. CORAL runs all methods with Claude Opus 4.6 under a common wall-clock budget, and uses a second model only for its own single- and multi-agent variants \citep{qu2026coral}. LEVI's controlled comparison reruns baselines with one model at 750 successful candidates, whereas its headline comparison uses published results from other models \citep{tanveer2026levi}. These designs motivate our joint comparison of search strategy, orchestration, models, and both budget units across task domains.

\paragraph{Task domains.}
The domain labels distinguish mathematical construction (Math), performance-oriented algorithms for computer systems such as scheduling and load balancing evaluated in real systems or simulators (Systems), GPU kernel optimization (Kernel), model training and machine-learning engineering (ML), and optimization of prompts or multi-call LLM programs (Prompt/scaffold). The task-coverage figure combines Systems and Kernel under the explicit heading Systems / kernels. These domains describe evaluated problems rather than the tools used by a harness.

\paragraph{FML-bench reports.}
Figure~\ref{fig:motivation-comparison-coverage} distinguishes the earlier FML-bench report \citep{zou2025fmlbench} from the later controlled-search study \citep{zou2026fmlbench}. The labels v1 and v2 refer to these two reports, not to arXiv versions of one paper.

\section{Task Design and Evaluation}
\label{sec:task-implementation}

\subsection{Task selection}

The five tasks combine mathematical construction, kernel optimization, and language-model training within a common program-search interface. The mathematical tasks pose different geometric and functional search problems, TriMul couples numerical correctness with execution speed, and nanoGPT requires a training run to score each candidate. Their evaluation costs differ by orders of magnitude, which lets us relate harness behavior to the cost of experimentation. Each task defines a common initial program and scoring objective. The mathematical tasks derive from SkyDiscover's benchmark suite~\citep{skydiscover2026software}. TriMul derives from the GPU MODE kernel competition~\citep{gpumode2026trimul}, and the nanoGPT task derives from AutoResearch~\citep{karpathy2026autoresearch}.

\subsection{Mathematical construction}

\paragraph{Circle packing.}
A program constructs 26 circles in the unit square, maximizing the sum of radii. The evaluator checks array dimensions, nonnegative radii, containment, and pairwise non-overlap, with an absolute tolerance of $10^{-9}$, stricter than the $10^{-6}$ used by the OpenEvolve verifier \citep{openevolve2025software}. It recomputes the radius sum and divides it by $2.6359830849$, the best entry on the EinsteinArena leaderboard \citep{einsteinarena2026}, to obtain the normalized score. Candidate execution has a 300-second limit.

\paragraph{Heilbronn (convex region).}
A program returns 13 distinct, finite planar points with positive convex-hull area. The objective is the smallest of their 286 triangle areas divided by the hull area. Points may lie inside the hull, and a collinear triple gives objective zero. We compute orientations and areas using exact rational arithmetic on the submitted binary floating-point coordinates, then round the final ratio. This preserves scale invariance without a proximity threshold. The score divides the ratio by $0.030936889034895654$.

\paragraph{Second autocorrelation inequality.}
A program constructs a sampled nonnegative function to maximize
\begin{equation}
 C_2(f)=\frac{\lVert f*f\rVert_2^2}
 {\lVert f*f\rVert_1\lVert f*f\rVert_\infty}.
\end{equation}
The evaluator uses the reference implementation's discrete convolution and piecewise-linear integration, including zero endpoints. The array must be finite, nonempty, and match its declared integer length. Values below $-10^{-6}$ are rejected. Remaining negative values are clipped to zero, and the resulting function must be nonzero. Rescaling by its maximum amplitude before convolution preserves the objective while avoiding uniform-amplitude underflow or overflow. The evaluator independently computes the objective, rejects nonfinite results, and reports $C_2/0.96359$, where $0.96359$ is the best entry on the EinsteinArena leaderboard \citep{einsteinarena2026}.

\subsection{GPU tasks}

\paragraph{Triangle multiplicative update.}
TriMul candidates implement the complete outgoing forward update, including normalization, projections, masking, gates, and triangle contraction. The evaluator uses 18 correctness configurations and seven timing configurations. All TriMul evaluations run on a single NVIDIA H100 GPU. Outputs must have the required shape and device, finite float32 values, and elementwise error bounded by $0.02+0.02|y_{\mathrm{ref}}|$. Following the GPU MODE ranking procedure as used by TTT-Discover \citep{gpumode2026trimul,tttdiscover2026gpu}, each timed call advances the case seed by 13 and regenerates inputs. Weight generation uses the same seed. Outputs are checked on preserved inputs outside CUDA-event timing, allowing compilation caches while testing each newly generated case. The score is $3000/g$, where $g$ is the geometric mean of the seven mean latencies in microseconds and 3000 is a common normalization constant. The Python kernel interface accepts compiled PyTorch implementations.

\paragraph{Language-model training.}
The nanoGPT candidates optimize architecture, optimizer, and training strategy using ten fixed ClimbMix training shards and an 8192-token BPE tokenizer. The shared baseline uses FlashAttention-2 in place of the FlashAttention-3 kernel that the upstream script loads at runtime, for compatibility with our execution environment. Each complete training script receives 300 seconds of active training after eleven untimed warmup updates. The final completed update may cross this threshold. Startup, compilation during warmup, and validation lie outside this timer, with a separate 600-second limit on the complete process.

We report validation performance in bits per byte (BPB), measured at sequence length 2048 in a fixed packed order. BPB converts the summed target cross-entropy to bits and normalizes by the corresponding byte count, excluding zero-byte tokens from both totals. The evaluator score used during search is negative BPB. Task rules require causal prediction, training on the designated training shards, and unchanged timing and scoring. The fixed validation shard supplies search feedback.

\subsection{Execution and cost controls}

Mathematical evaluations use one CPU with GPUs hidden. GPU evaluations use one assigned device under a shared lock. Offline execution, private process and file namespaces, and read-only task and data mounts separate candidate workspaces from other runs. Queueing time is excluded from candidate execution limits. Task preparation and source identities are recorded with each run.

The API allowance excludes evaluation compute. If a run is resumed from a checkpoint, its search state and cost counters are restored together, so budget comparisons follow the search that the run retains.

We checked the evaluators using numerical boundary tests and comparisons with reference components, and evaluated the initial programs for both GPU tasks at full size on an H100.

\section{\revise{Harness Integration}}
\label{sec:native-reference-porting}

\paragraph{\revise{Sources.}}
\revise{AIDE, AI Scientist v2, and AutoResearch FML reuse FML-bench's controllers, journals, and editor~\citep{zou2026fmlbench}; AI Scientist v2 refers to this implementation of its search. ShinkaEvolve and OpenEvolve use their reference implementations~\citep{lange2025shinkaevolve,openevolve2025software}. AdaEvolve and GEPA use SkyDiscover, where GEPA is a scalar-score adaptation~\citep{skydiscover2026software}. AutoScientists uses its reference agent workflow~\citep{gao2026autoscientists}. Best-of-$N$ and SCS are our implementations of the procedures in \citet{gideoni2026simple}.}

\label{sec:ablation-contract}
\revise{CLI follows the AutoResearch edit--evaluate--keep/revert workflow in Claude Code~\citep{karpathy2026autoresearch}. FML's controller enforces acceptance; CLI's agent makes keep/revert decisions. They also differ in editing and context management. Table~\ref{tab:porting-policies} summarizes the integrations.}

\begin{table*}[t]
\centering
\footnotesize
\setlength{\tabcolsep}{4pt}
\renewcommand{\arraystretch}{1.12}
\begin{tabular}{@{}>{\raggedright\arraybackslash}p{0.15\textwidth}>{\raggedright\arraybackslash}p{0.16\textwidth}>{\raggedright\arraybackslash}p{0.32\textwidth}>{\raggedright\arraybackslash}p{0.31\textwidth}@{}}
\toprule
\revise{Harness} & \revise{Implementation} & \revise{Search mechanisms} & \revise{Integration choices} \\
\midrule
\revise{Best-of-$N$} & \revise{Local implementation} & \revise{Independent proposals without search history.} & \revise{Common task and initial-program context.} \\
\addlinespace
\revise{AutoResearch FML} & \revise{FML-bench} & \revise{Greedy acceptance and crash debugging.} & \revise{Common evaluator; native editor and history.} \\
\addlinespace
\revise{AutoResearch CLI} & \revise{Claude Code} & \revise{Instructed edit--evaluate--keep/revert loop.} & \revise{AutoResearch instructions using the common task specification.} \\
\addlinespace
\revise{AIDE} & \revise{FML-bench} & \revise{Draft/debug/improve selection.} & \revise{Common evaluator; native journals and editor.} \\
\addlinespace
\revise{AI Scientist v2} & \revise{FML-bench} & \revise{Ideas, reflections, and stage journals.} & \revise{Common task/evaluator; adapted outer scheduling.} \\
\addlinespace
\revise{SCS} & \revise{Local implementation} & \revise{Sampling examples from the preceding generation.} & \revise{Full-program proposals with code-and-score context.} \\
\addlinespace
\revise{OpenEvolve} & \revise{Reference implementation} & \revise{Population and archive search.} & \revise{Full-file or diff editing from author configurations; one worker.} \\
\addlinespace
\revise{ShinkaEvolve} & \revise{Reference implementation} & \revise{Islands, mixed edits, and asynchronous scheduling.} & \revise{Novelty settings from author configurations; local embeddings and one backbone.} \\
\addlinespace
\revise{AdaEvolve} & \revise{SkyDiscover} & \revise{Adaptive islands, migration, and guidance.} & \revise{Program-length limit adjusted for context.} \\
\addlinespace
\revise{GEPA} & \revise{SkyDiscover scalar adaptation} & \revise{Selection, rejection history, and merging.} & \revise{Program-length limit adjusted for context.} \\
\addlinespace
\revise{AutoScientists} & \revise{Reference implementation} & \revise{Native agent roles and parallel analysis.} & \revise{Sequential experiment dispatch and shared accounting.} \\
\bottomrule
\end{tabular}
\caption{\revise{Implementation sources, search mechanisms, and integration choices, ordered as in Table~\ref{tab:results-common60}.}}
\label{tab:porting-policies}
\end{table*}

\begin{figure*}[t]
\centering
\includegraphics[width=\textwidth]{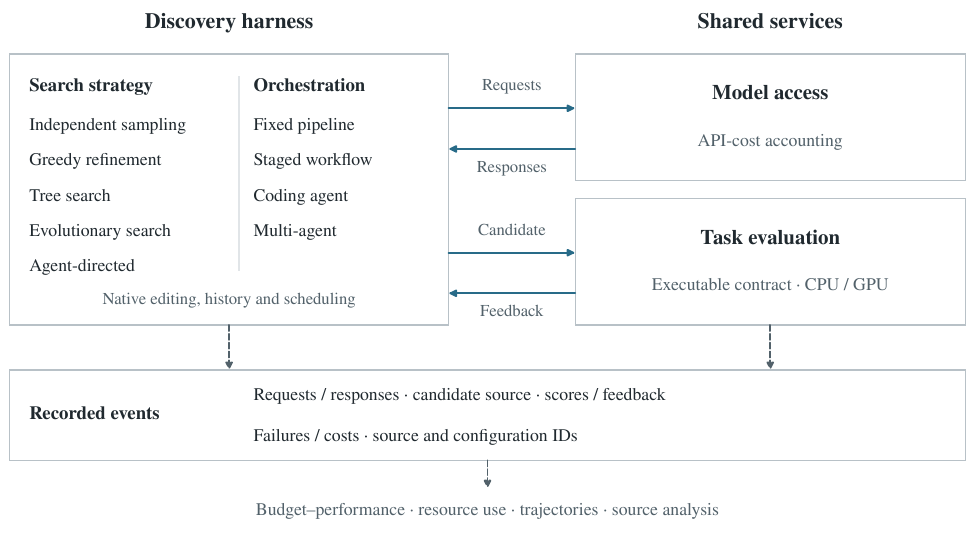}
\caption{Shared infrastructure for discovery harnesses. Solid arrows show execution and evaluation feedback. Dashed arrows show recorded events. The recorded requests, candidate programs, evaluations, and costs support budget--performance comparisons and analyses of search trajectories and final solutions.}
\label{fig:discovery-infrastructure}
\end{figure*}

\paragraph{\revise{Common interface.}}
\label{sec:infra-contract}
\revise{All harnesses receive the same initial program, task specification, scoring objective, and validity checks, with no additional task-specific solution hints. Native roles, histories, and editing instructions remain. Evaluated artifacts are complete programs; model responses may be full programs, diffs, SEARCH/REPLACE blocks, or file-tool calls. Native edit formats take precedence over conflicting common output instructions. Coding agents follow a no-web-access policy. Shared evaluation and API-cost accounting are shown in Figure~\ref{fig:discovery-infrastructure}.}

\paragraph{\revise{Configurations.}}
\revise{For reference-code integrations, we use the authors' configuration for the task when available and their defaults otherwise, with the changes summarized above. We do not tune on our evaluation scores. We account for instructions, program examples, search history, and reserved output when setting limits for the model's context window. GEPA's lower program cap accommodates multiple examples and rejection records; nanoGPT uses a higher cap to admit its initial program. OpenEvolve maps nanoGPT scores to positive fitness, preserving rankings but changing proportional selection weights. Exact versions and settings are recorded with the experiments.}

\paragraph{\revise{Faithfulness checks.}}
\revise{We compared controller/editor execution and recorded request--evaluation--feedback exchanges against the reference workflows, including failed edits and long programs. Checks confirmed the intended controller/editor paths and feedback flow in the cases inspected. Our results describe the harnesses as integrated here, including the changes above.}

\section{Supplementary Results}
\label{sec:results-appendix}

\renewcommand{\dbltopfraction}{0.95}
\renewcommand{\dblfloatpagefraction}{0.65}
\setcounter{dbltopnumber}{4}

\subsection{Scores and Replication}
\label{sec:app-results-metrics}

\paragraph{Scores.} For run $r$, let $V_r^{\mathrm{API}}(b)$ be its best valid score within API budget $b$ and $V_r^{\mathrm{eval}}(k)$ its best valid score within its first $k$ candidates, with scores in raw objective units, negated for latency and BPB so that higher is better. A configuration's reported outcome is the best over its runs, $B^u(x)=\max_r V_r^u(x)$. We recover raw objectives from logged evaluator scores as $2.6359830849s$ for circle packing, $0.030936889034895654s$ for Heilbronn, $0.96359s$ for C$_2$, $3000/s$\,$\mu$s for TriMul, and $-s$ BPB for nanoGPT, where TriMul and nanoGPT are minimized. Mean latency is computed from the latencies of individual runs, because inverting the mean score would give a different quantity. The normalization constants only set the scale of each evaluator and are not claims about current records.

\paragraph{Replication.} All 286 runs contribute a result within \$60. On the first four tasks, every harness--model configuration has three runs (seeds 7, 42, and 123). On nanoGPT, every configuration has one run with seed 42, because each candidate requires a training run. In total, 88 configurations report a best of three and 22 report a single run.

\paragraph{Ties.}
All rankings treat absolute differences of at most $10^{-6}$ in each task's raw performance as ties, including on circle packing. For TriMul this tolerance is in $\mu$s, and for nanoGPT it is in BPB. On circle packing, six results with Opus span only 2.6359830633 to 2.6359830914, all within $10^{-7}$ of the best known value on the EinsteinArena leaderboard, 2.6359830849. The checker accepts overlaps and boundary violations of up to $10^{-9}$, so the 26 radii can grow by a combined amount on the order of $10^{-8}$, which matches the spread among these results. Differences at this scale therefore reflect the checker's tolerance rather than better packings.

\paragraph{Best-of-three versus mean.} Table~\ref{tab:app-mean-robustness} repeats the main comparisons using the mean of three runs instead of the best. All ten task--model combinations still contain flipped pairs between candidate-matched and cost-matched rankings, and the two rankings have different leaders in seven combinations, compared with five for best-of-three. With Sonnet on Heilbronn, seven rather than ten harnesses beat Best-of-$N$, and 23 rather than 29 of 55 pairs flip.
\begin{table}[t]
\centering\small
\setlength{\tabcolsep}{4pt}
\begin{tabular}{@{}llrrrr@{}}
\toprule
 & & \multicolumn{2}{c}{Beat Best-of-$N$} & \multicolumn{2}{c}{Flipped pairs} \\
\cmidrule(lr){3-4}\cmidrule(l){5-6}
Task & Model & Best & Mean & Best & Mean \\
\midrule
Circle & Opus & 9/10 & 9/10 & 4/55 & 12/55 \\
Circle & Sonnet & 3/10 & 3/10 & 9/55 & 9/55 \\
Heilbronn & Opus & 10/10 & 9/10 & 8/55 & 6/55 \\
Heilbronn & Sonnet & 10/10 & 7/10 & 29/55 & 23/55 \\
C$_2$ & Opus & 6/10 & 6/10 & 14/55 & 15/55 \\
C$_2$ & Sonnet & 6/10 & 5/10 & 21/55 & 18/55 \\
TriMul & Opus & 9/10 & 10/10 & 5/55 & 8/55 \\
TriMul & Sonnet & 8/10 & 8/10 & 22/55 & 27/55 \\
nanoGPT & Opus & 10/10 & 10/10 & 21/55 & 21/55 \\
nanoGPT & Sonnet & 7/10 & 7/10 & 10/55 & 10/55 \\
\bottomrule
\end{tabular}
\caption{Main comparisons with the best and with the mean of three runs. Beat Best-of-$N$ counts search harnesses that score better than Best-of-$N$ with the same model at \$60. Flipped pairs count harness pairs whose order differs between ranking after $K$ candidates and ranking at \$60. nanoGPT has one run per configuration, so its best and mean coincide.}
\label{tab:app-mean-robustness}
\end{table}

\subsection{Budget and Search Strategy}
\label{sec:app-results-resources}
\label{sec:app-framing}

This section supports Sections~\ref{sec:results-simple} and~\ref{sec:results-budget}. All analyses use the same 286 runs as Table~\ref{tab:results-common60}, each within its first \$60 of API cost, and ranks treat absolute differences of at most $10^{-6}$ in raw performance as ties.

\paragraph{Results by budget.} Tables~\ref{tab:results-stages} and~\ref{tab:results-stages:gpu} report all harnesses at \$20, \$40, and \$60. All 110 configurations are represented at each allowance, using the full 286-run cohort.
\begin{table*}[tp]
\centering\small
\setlength{\tabcolsep}{3pt}
\begin{tabular*}{\textwidth}{@{\extracolsep{\fill}}lrrrrrr@{}}
\toprule
Harness & \multicolumn{3}{c}{Opus 4.6} & \multicolumn{3}{c}{Sonnet 4.5} \\
\cmidrule(lr){2-4}\cmidrule(l){5-7}
 & \$20 & \$40 & \$60 & \$20 & \$40 & \$60 \\
\midrule
\multicolumn{7}{l}{\textit{Circle}} \\
AdaEvolve & 2.635983 & 2.635983 & 2.635983 & 2.635983 & 2.635983 & 2.635983 \\
AI Scientist v2 & 2.635983 & 2.635983 & 2.635983 & 2.524413 & 2.558337 & 2.559643 \\
AIDE & 2.626400 & 2.626965 & 2.626965 & 2.441202 & 2.443888 & 2.447600 \\
AutoResearch FML & 2.629467 & 2.633776 & 2.633776 & 2.501077 & 2.508356 & 2.510200 \\
AutoResearch CLI & 2.635983 & 2.635983 & 2.635983 & 2.516000 & 2.516000 & 2.516000 \\
AutoScientists & 2.635977 & 2.635983 & 2.635983 & 2.187151 & 2.280891 & 2.318887 \\
Best-of-$N$ & 2.624663 & 2.624663 & 2.624663 & 2.500000 & 2.541421 & 2.541421 \\
GEPA & 2.628843 & 2.635983 & 2.635983 & 2.441480 & 2.451646 & 2.452246 \\
OpenEvolve & 2.622976 & 2.635680 & 2.635716 & 2.356704 & 2.428118 & 2.493088 \\
SCS & 2.582337 & 2.616361 & 2.616361 & 2.372549 & 2.384451 & 2.384600 \\
ShinkaEvolve & 2.635983 & 2.635983 & 2.635983 & 2.635983 & 2.635983 & 2.635983 \\
\midrule
\multicolumn{7}{l}{\textit{Heilbronn}} \\
AdaEvolve & 0.02877698 & 0.02877698 & 0.03081805 & 0.02718022 & 0.02841689 & 0.02841790 \\
AI Scientist v2 & 0.03088497 & 0.03088497 & 0.03088497 & 0.02776485 & 0.02776485 & 0.02776485 \\
AIDE & 0.03055259 & 0.03055259 & 0.03055259 & 0.02820398 & 0.02835413 & 0.02872733 \\
AutoResearch FML & 0.03021161 & 0.03036668 & 0.03075024 & 0.02776852 & 0.02869064 & 0.02927569 \\
AutoResearch CLI & 0.03093720 & 0.03093721 & 0.03093721 & 0.02899635 & 0.02899635 & 0.02899635 \\
AutoScientists & 0.03093721 & 0.03093721 & 0.03093721 & 0.02166173 & 0.02225570 & 0.02725154 \\
Best-of-$N$ & 0.02513195 & 0.02782003 & 0.02791288 & 0.02575815 & 0.02640649 & 0.02640649 \\
GEPA & 0.02808756 & 0.02960191 & 0.02960191 & 0.02774283 & 0.02780154 & 0.02827424 \\
OpenEvolve & 0.02798868 & 0.02866903 & 0.02866903 & 0.02761144 & 0.02761144 & 0.02857527 \\
SCS & 0.02778983 & 0.02852976 & 0.02852976 & 0.02811654 & 0.02811654 & 0.02826225 \\
ShinkaEvolve & 0.03017315 & 0.03017315 & 0.03020709 & 0.02941289 & 0.02941289 & 0.02983062 \\
\midrule
\multicolumn{7}{l}{\textit{C$_2$}} \\
AdaEvolve & 0.879838 & 0.879838 & 0.879838 & 0.897747 & 0.897747 & 0.897747 \\
AI Scientist v2 & 0.901392 & 0.901392 & 0.901392 & 0.911857 & 0.911857 & 0.911857 \\
AIDE & 0.873479 & 0.873479 & 0.873479 & 0.925022 & 0.926955 & 0.927892 \\
AutoResearch FML & 0.878174 & 0.878174 & 0.879425 & 0.923080 & 0.924951 & 0.925212 \\
AutoResearch CLI & 0.930179 & 0.933050 & 0.936708 & 0.920758 & 0.920959 & 0.921058 \\
AutoScientists & 0.923365 & 0.935851 & 0.935851 & 0.911654 & 0.916199 & 0.916199 \\
Best-of-$N$ & 0.881106 & 0.881106 & 0.881106 & 0.911957 & 0.911957 & 0.911957 \\
GEPA & 0.877511 & 0.877669 & 0.877918 & 0.892647 & 0.895549 & 0.898209 \\
OpenEvolve & 0.893351 & 0.893351 & 0.893351 & 0.900771 & 0.902302 & 0.902302 \\
SCS & 0.893542 & 0.893542 & 0.893542 & 0.907594 & 0.915948 & 0.915948 \\
ShinkaEvolve & 0.881221 & 0.881221 & 0.881221 & 0.927464 & 0.928288 & 0.929052 \\
\bottomrule
\end{tabular*}
\caption{Best score of each harness at \$20, \$40, and \$60 of API cost on the mathematical tasks, from the same runs as Table~\ref{tab:results-common60}. All eleven harnesses have a reported configuration score at each allowance. The GPU tasks appear in Table~\ref{tab:results-stages:gpu}.}
\label{tab:results-stages}
\end{table*}

\begin{table*}[tp]
\centering\small
\setlength{\tabcolsep}{3pt}
\begin{tabular*}{\textwidth}{@{\extracolsep{\fill}}lrrrrrr@{}}
\toprule
Harness & \multicolumn{3}{c}{Opus 4.6} & \multicolumn{3}{c}{Sonnet 4.5} \\
\cmidrule(lr){2-4}\cmidrule(l){5-7}
 & \$20 & \$40 & \$60 & \$20 & \$40 & \$60 \\
\midrule
\multicolumn{7}{l}{\textit{TriMul ($\mu$s)}} \\
AdaEvolve & 2699 & 2265 & 2194 & 2565 & 2014 & 2014 \\
AI Scientist v2 & 4726 & 4658 & 3400 & 6647 & 6647 & 6647 \\
AIDE & 2591 & 2385 & 2142 & 2127 & 1888 & 1814 \\
AutoResearch FML & 1836 & 1667 & 1667 & 5143 & 2761 & 2761 \\
AutoResearch CLI & 3127 & 2369 & 1290 & 6650 & 6623 & 6614 \\
AutoScientists & 3358 & 1311 & 1138 & 8552 & 8462 & 6257 \\
Best-of-$N$ & 5049 & 4673 & 4673 & 6296 & 6296 & 6296 \\
GEPA & 6161 & 6161 & 5751 & 4363 & 4356 & 1761 \\
OpenEvolve & 4143 & 4114 & 4114 & 6903 & 6381 & 4605 \\
SCS & 3723 & 3723 & 3723 & 2076 & 2062 & 2062 \\
ShinkaEvolve & 3832 & 2693 & 2534 & 4358 & 2567 & 2564 \\
\midrule
\multicolumn{7}{l}{\textit{nanoGPT (BPB)}} \\
AdaEvolve & 0.986484 & 0.986484 & 0.984181 & 0.987416 & 0.987416 & 0.987013 \\
AI Scientist v2 & 1.007868 & 1.006840 & 1.006526 & 1.003009 & 1.003009 & 0.992988 \\
AIDE & 1.002243 & 0.989212 & 0.986143 & 0.991895 & 0.991410 & 0.991321 \\
AutoResearch FML & 0.988729 & 0.988729 & 0.988436 & 0.985525 & 0.985525 & 0.985525 \\
AutoResearch CLI & 0.991254 & 0.983703 & 0.981900 & 0.993602 & 0.993602 & 0.993602 \\
AutoScientists & 1.001839 & 0.994368 & 0.991438 & 1.011452 & 1.008418 & 1.007965 \\
Best-of-$N$ & 1.007293 & 1.007293 & 1.007293 & 1.002225 & 1.002225 & 1.002225 \\
GEPA & 0.983060 & 0.982794 & 0.982206 & 0.986644 & 0.981753 & 0.981542 \\
OpenEvolve & 0.991512 & 0.991512 & 0.991183 & 0.991767 & 0.990995 & 0.989528 \\
SCS & 0.989525 & 0.989525 & 0.989525 & 1.008401 & 1.008401 & 1.008401 \\
ShinkaEvolve & 0.990108 & 0.989631 & 0.989631 & 1.008195 & 1.007409 & 1.002507 \\
\bottomrule
\end{tabular*}
\caption{Best score of each harness at \$20, \$40, and \$60 of API cost on the GPU tasks, from the same runs as Table~\ref{tab:results-common60}. All eleven harnesses have a reported configuration score at each allowance. The mathematical tasks appear in Table~\ref{tab:results-stages}.}
\label{tab:results-stages:gpu}
\end{table*}

\paragraph{Ranking reversals between budget units.} For each task--model combination, the common candidate count is $K=\min_{h,r}N_{h,r}(60)$ over all eleven harnesses $h$ and their runs $r$, where $N_{h,r}(60)$ is the number of candidates that run $r$ of harness $h$ completes within \$60. This gives $K=18$ and 45 for circle packing with Opus and Sonnet, 18 and 36 for Heilbronn, 21 and 35 for C$_2$, 33 and 35 for TriMul, and 49 and 41 for nanoGPT. Of the 550 harness pairs, 143 flip with best-of-three scores and 149 with mean scores (Table~\ref{tab:app-mean-robustness}). A variant that sets the count separately for each pair, as the minimum over all runs of both harnesses, yields 57 of 550 flipped pairs with best scores and 60 of 550 with mean scores; with best scores, every task--model combination contains a flip. These comparisons read earlier parts of the same searches rather than rerunning them with smaller budgets.

\paragraph{Budget size.} Between \$20 and \$60, 68 of 550 harness pairs (12\%) flip across all ten task--model combinations in Tables~\ref{tab:results-stages} and~\ref{tab:results-stages:gpu}. Flips are rarest on C$_2$, with none of 55 pairs with Opus, and most frequent on the GPU tasks, where a different harness leads at \$20 than at \$60 in all four task--model combinations. SCS counts as evolutionary search in Section~\ref{sec:results-simple} because its proposals condition on earlier programs.

\subsection{Model Comparisons}
\label{sec:app-results-backbone}

This section supports Section~\ref{sec:results-model}. Between the two models, 112 of the 275 harness pairs flip under the $10^{-6}$ tolerance in raw performance, namely 13, 24, 25, 31, and 19 of 55 on circle packing, Heilbronn, C$_2$, TriMul, and nanoGPT, and Figure~\ref{fig:results-model} reports Kendall's $\tau_b$ for the same comparison. On the four replicated tasks, 143 of 220 harness pairs are separated under at least one model and 29 under both; 61 and 8 of these pairs, respectively, reverse their best-run order between models. Separation requires every run of one harness to beat every run of the other by more than $10^{-6}$ in raw performance. Table~\ref{tab:framing-choice} compares two changes at the same \$60 budget, upgrading the model from Sonnet to Opus within a harness and switching from Best-of-$N$ to the best harness within a model. The model upgrade is measured on Best-of-$N$, and the median upgrade across all eleven harnesses is reported separately. Median gains over sampling use the ten other harnesses. Because the best harness is chosen after seeing the results, its advantage excludes the cost of finding it in advance.
\begin{table*}[t]
\centering\footnotesize
\setlength{\tabcolsep}{3pt}
\begin{tabular}{@{}lrrrrr@{}}
\toprule
Task & BoN upgrade & Median upgrade & Best search S & Best search O & Median gain S / O \\
\midrule
Circle & 0.08324 & 0.12358 & 0.09456 & 0.01132 & -0.03978 / 0.01132 \\
Heilbronn & 0.00151 & 0.00151 & 0.00342 & 0.00302 & 0.00209 / 0.00274 \\
C$_2$ & -0.03085 & -0.02029 & 0.01709 & 0.05560 & 0.00412 / 0.00618 \\
TriMul & 1623 & 492 & 4534 & 3535 & 3633 / 2309 \\
nanoGPT & -0.00507 & 0.00283 & 0.02068 & 0.02539 & 0.01007 / 0.01831 \\
\bottomrule
\end{tabular}
\caption{Effect of changing the model or the harness at \$60, in each task's units with positive values denoting improvement. BoN upgrade moves Best-of-$N$ from Sonnet to Opus, and median upgrade gives the median of this change over all eleven harnesses. Best search moves from Best-of-$N$ to the best harness under the given model, which is chosen after seeing the results. Median gain is the median gain of the ten search harnesses over Best-of-$N$. TriMul reports latency reduction in $\mu$s and nanoGPT BPB reduction.}
\label{tab:framing-choice}
\end{table*}

\paragraph{Models at a common candidate count.}
Section~\ref{sec:results-model} compares the two models after the same number of evaluations, the smaller of their $K$ from Appendix~\ref{sec:app-results-resources}, so that every run of both models reaches it within \$60: 18 candidates on circle packing and Heilbronn, 21 on C$_2$, 33 on TriMul, and 41 on nanoGPT. Each harness is represented by the best of its runs at that count, with differences within $10^{-6}$ in raw units treated as ties. Opus leads for all eleven harnesses on circle packing and for ten of eleven on Heilbronn (all but AIDE) and TriMul (all but AdaEvolve); Sonnet leads for eight of eleven on C$_2$ (all but CLI, AutoScientists, and OpenEvolve), including Best-of-$N$. On nanoGPT, which has one run per configuration, Opus leads for five harnesses and Sonnet for six. Of the four harnesses that score better with Sonnet on TriMul at \$60, AIDE, SCS, and GEPA trail Opus at 33 candidates, whereas AdaEvolve leads with Sonnet at both budgets. Because later candidates build on earlier ones, these comparisons also reflect how well each model uses feedback from earlier candidates.

On C$_2$, 30 of 33 Sonnet programs and 10 of 33 Opus programs use gradient optimization as their core method; counting retained label alternatives gives 27--32 and 9--12.

\subsection{Solution Labels}
\label{sec:app-labels}

Three analyses in Section~\ref{sec:results-mechanism} describe programs with labels assigned from their source code. \emph{Edit labels} describe what an improving program changes relative to a comparison program: its recorded parent for ancestry comparisons, or the preceding best program for improvement paths and the all-harness edit analysis. \emph{Solution labels} describe the method of each run's final program. Each axis has a fixed set of task-specific categories, listed in Table~\ref{tab:label-codebook}, plus \emph{other} and \emph{unknown}, and the labeling model selects one category per axis, keeping alternatives when a program fits several. The representation is the form in which a program expresses its solution, such as a parameterization of a construction, a computation graph, or a model architecture. The core method is the main algorithm the program uses to produce that solution, and the stage structure is how the program divides this computation into phases, such as a single pass, several starting points, or coarse-to-fine refinement. All three axes describe the final program rather than the search that produced it. Two programs share a label on an axis when their selected categories or any of their retained alternatives coincide.

\paragraph{Codebooks.} Edit labels use nine categories that can co-occur, whose names follow the edit taxonomy of EvoTrace \citep{pelleriti2026evolve}, namely bug fix, external dependency, architectural change, composition, local refinement, pruning, refactor, efficiency, and hyperparameter tuning. We turn each category into a decision rule. For example, hyperparameter tuning requires a changed value that reaches the code that uses it, efficiency requires a visible reduction in operations or stored intermediates, and an architectural change requires replacing the core solver, representation, or decomposition. Solution labels describe each final program along three axes, its representation, its core method, and its stage structure, with categories defined separately for each task (Table~\ref{tab:label-codebook}).
\begin{table*}[t]
\centering\small
\setlength{\tabcolsep}{4pt}
\begin{tabular}{@{}lp{0.25\textwidth}p{0.29\textwidth}p{0.29\textwidth}@{}}
\toprule
Task & Representation & Core method & Stage structure \\
\midrule
Circle & fixed coordinates; centers and radii; centers with derived radii; geometric parameterization; mixed & direct construction; constrained nonlinear optimization; gradient penalty optimization; derivative-free search; solver hybrid & single pass; single local search; multistart local search; global then local; continuation then refinement; mixed multistage \\
Heilbronn & free points; convex polygon parameterization; boundary points; low-dimensional geometric layout; mixed & deterministic construction; direct min-area optimization; smoothed min-area optimization; constrained nonlinear optimization; derivative-free search; solver hybrid & single pass; single local search; multistart local search; global then local; continuation then refinement; mixed multistage \\
C$_2$ & sampled function values; piecewise constant segments; parametric function; mixed & gradient optimization; analytic-gradient quasi-Newton; finite-difference local search; derivative-free search; gradient then quasi-Newton; solver hybrid; constructive & single fixed resolution; multistart fixed resolution; independent resolution sweep; coarse to fine; coarse to fine with multistart; multistage same resolution; mixed multistage \\
TriMul & logical operator graph; materialized operator graph; reordered or transposed graph; fused intermediate avoidance; shape-dependent graph & library GEMM/BMM; custom Triton; library--custom hybrid; compiled library graph; mixed routes & library pipeline; compiled pipeline; projection fusion; output fusion; projection and output fusion; fully fused custom; shape dispatch mix \\
nanoGPT & transformer decoder; modified transformer decoder; non-transformer model & AdamW; Adam; Muon; SGD; optimizer hybrid; custom update & fixed single-phase recipe; warmup--decay recipe; multiphase curriculum; progressive model or sequence; mixed multistage \\
\bottomrule
\end{tabular}
\caption{Solution-label categories for each task and axis. Every axis also allows \emph{other} and \emph{unknown}.}
\label{tab:label-codebook}
\end{table*}
\begin{figure*}[t]
\centering
\begin{tikzpicture}[
  font=\small,
  box/.style={draw, rounded corners=2pt, align=center, minimum height=1.9cm, text width=2.3cm, inner sep=3pt},
  result/.style={box, fill=gray!12},
  arr/.style={-{Stealth[length=2mm]}, thick},
  node distance=0.6cm]
\node[box] (src) {\textbf{Source code}\\[2pt] final program, or a source pair};
\node[box, right=of src] (pass) {\textbf{Labeling pass}\\[2pt] Claude model, cites source lines};
\node[box, right=of pass] (check) {\textbf{Automatic checks}\\[2pt] format and citation checks};
\node[box, right=1.5cm of check] (adj) {\textbf{Adjudication}\\[2pt] Claude model accepts or rejects each claim};
\node[result, right=of adj] (lab) {\textbf{Labels}\\[2pt] selected category and alternatives};
\draw[arr] (src) -- (pass);
\draw[arr] (pass) -- (check);
\draw[arr] (check) -- node[above, font=\scriptsize, align=center] {disagree or\\uncertain} (adj);
\draw[arr] (adj) -- (lab);
\draw[arr] (check.south) -- ++(0,-0.45) -| node[pos=0.25, below, font=\scriptsize] {passes agree (edit labels only)} (lab.south);
\node[font=\scriptsize, align=center, above=0.12cm of pass] {harness, model, score,\\and seed hidden};
\end{tikzpicture}
\caption{Primary model-assisted labeling workflow (Appendix~\ref{sec:app-labels}). Annotations cite source evidence; disagreements and invalid responses receive further source review. Alternative interpretations are retained.}
\label{fig:label-pipeline}
\end{figure*}
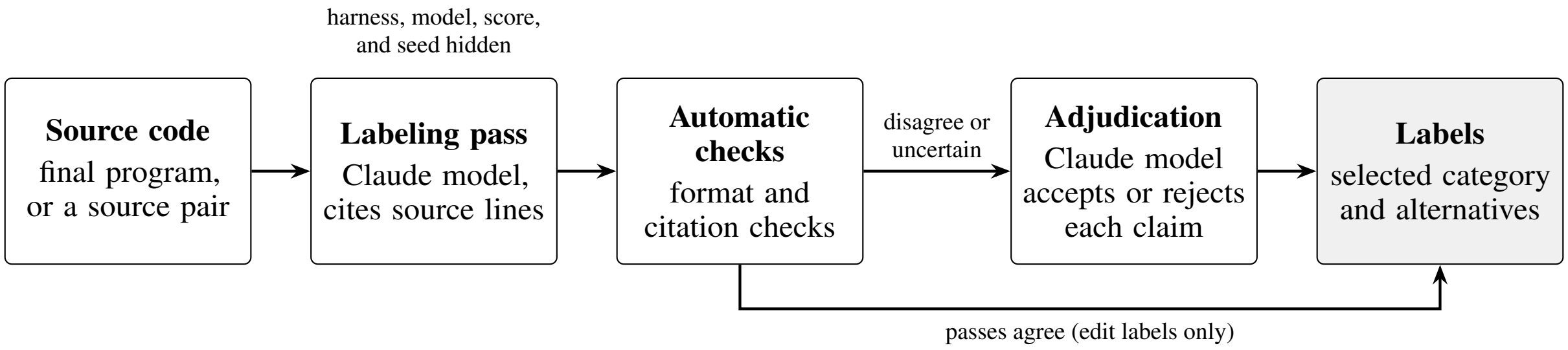

\paragraph{Procedure.} Figure~\ref{fig:label-pipeline} summarizes the primary labeling workflow. We use source-based, model-assisted annotations, with Claude Opus 4.6 and Sonnet 4.6 for the primary passes. Annotation packets contain complete, line-numbered source code and, for edit labels, the comparison program and diff; they omit harness, discovery-model, score, and seed metadata. Annotations cite supporting source lines. Responses undergo format and citation checks, and disagreements or invalid responses receive further source review. Alternative interpretations are retained for conservative comparisons. No program is executed during labeling.

\paragraph{Use in the analyses.} Because the labels are assigned by models, we use them only for descriptive comparisons. Section~\ref{sec:results-model} compares the two models under the conservative reading, in which any shared alternative counts as agreement, which can only reduce the number of programs that differ; other counts in the main text use the selected categories, and Appendix D.5 also reports the conservative counts.

\subsection{What Search Changes}
\label{sec:app-results-budget}

This section supports the first part of Section~\ref{sec:results-mechanism}.

\paragraph{Size of improvements.} For the gain, ancestry, edit-category, and improvement-path analyses, an improvement is a gain of more than $10^{-6}$ over a run's preceding best raw performance after its first valid program. Gain magnitudes are measured in each task's original objective units: an increase for the mathematical objectives and a decrease for latency and BPB. Across all 286 runs, these analyses retain 3,678 improvements, and a run's total gain in these analyses is the sum of the retained gains within \$60. The same raw-gain threshold is used in Table~\ref{tab:framing-behavior}. The recorded best-so-far trajectory is unchanged; the threshold filters the events used in these analyses. The three largest improvements of a run account for a median 88.3\% of its total gain. A large improvement is one worth at least 10\% of the total gain. After \$40, 146 runs still improve but only 26 make a large improvement, and with thresholds of 5\% and 20\% instead of 10\%, 43 and 14 runs do so. The share of a run's gain that comes from its last \$20, averaged over runs, is 0.8\% on circle packing, 1.7\% on Heilbronn, 3.9\% on C$_2$, 7.8\% on TriMul, and 8.0\% on nanoGPT.

\paragraph{Reuse of older programs.} This analysis uses recorded parent links; Best-of-$N$ and SCS record none. An older parent is a noninitial program first evaluated at least ten attempts earlier whose source differs from the current best. Among large improvements within \$60, such a parent is recorded for 22 of 72 OpenEvolve and 15 of 64 ShinkaEvolve improvements, compared with 3 of 41 for CLI, 0 of 28 for AIDE, and 0 of 61 for FML. CLI records 627 improvements above the raw-gain threshold, of which 566 have parent links; 86 of those links refer to an older parent, compared with 0 of 354 for FML. For CLI, the parent link identifies the program in the agent-maintained backup file at evaluation time. These counts describe recorded ancestry.

\paragraph{Edit categories.} For each run, we compute the fraction of its improving programs that carry each edit category relative to the preceding best program and the share of the run's gain that these programs account for, averaged equally over runs, harnesses, and models. Categories can overlap. On nanoGPT, all 241 improvements from all 22 runs and eleven harnesses enter this analysis. Hyperparameter changes appear in 83.0\% of improvements and account for 92.0\% of total gain, using equal per-run weights. This gain share ranges from 67.5\% to 96.7\% across assignments of ambiguous labels, with hyperparameter tuning remaining the dominant category.
\label{sec:app-nanogpt-edits}

\paragraph{Examples of source changes.}
\label{sec:app-source-examples}
Table~\ref{tab:results-source-changes} pairs source changes with their recorded before-and-after measurements for the TriMul and nanoGPT examples.
\begin{table*}[!tbp]
\centering\small
\begin{tabularx}{\textwidth}{@{}>{\raggedright\arraybackslash}p{0.24\textwidth}X@{}}
\toprule
Run and observed gain & Source changes and recorded measurements \\
\midrule
TriMul / AutoScientists\newline Opus, seed7 & A revision fusing projection and gating is associated with latency changing from 3358 to 2325\,$\mu$s at \$23.22. A later tile/warp revision is associated with 1635 to 1331\,$\mu$s at \$32.63. \\[3pt]
nanoGPT / GEPA\newline Sonnet, seed42 & A revision halves effective batch size and lowers four learning rates together. Recorded BPB changes from 1.00775 to 0.99245 at \$4.14, and logged updates rise from 569 to 1096 at approximately 300 seconds, including 11 warmup steps. \\
\bottomrule
\end{tabularx}
\caption{Source changes and associated measurements for the examples in Section~\ref{sec:results-mechanism}. Multiple changes occur together within a revision, so these comparisons do not isolate their individual effects.}
\label{tab:results-source-changes}
\end{table*}

\paragraph{Search behavior.} Table~\ref{tab:framing-behavior} reports candidates after the initial program, the number that improve the preceding best raw performance by more than $10^{-6}$, and their percentage. This threshold uses the same numerical tolerance as the rankings. Each candidate is compared with the exact preceding best performance, including any earlier gains below the threshold. Across all 286 runs, 3,678 of the 118,984 noninitial candidates meet this threshold. The denominator includes invalid candidates and repeated programs. Each harness contributes 26 runs across ten task--model combinations. We compute each statistic per run, average runs within each combination, and then average the ten combinations equally. The improving percentage is therefore not the ratio of the two displayed mean counts.
\begin{table*}[t]
\centering\small
\setlength{\tabcolsep}{3pt}
\begin{tabular}{@{}lrrr@{}}
\toprule
Harness & Evaluations & Improving (\%) & Improvements \\
\midrule
Best-of-$N$ & 769 & 0.7 & 4.8 \\
AutoResearch FML & 391 & 4.3 & 13.5 \\
AutoResearch CLI & 471 & 11.3 & 22.9 \\
AIDE & 301 & 6.3 & 20.3 \\
AI Scientist v2 & 337 & 2.9 & 8.3 \\
SCS & 601 & 1.6 & 8.4 \\
OpenEvolve & 398 & 3.0 & 12.4 \\
ShinkaEvolve & 374 & 3.5 & 12.1 \\
AdaEvolve & 287 & 4.7 & 12.6 \\
GEPA & 374 & 4.8 & 16.1 \\
AutoScientists & 39 & 17.8 & 7.2 \\
\bottomrule
\end{tabular}
\caption{Search behavior within \$60 across all 286 runs, with 26 runs and ten task--model combinations per harness. All candidates after the initial program are counted, including invalid candidates and repeated programs. Improvements count candidates that improve the preceding best raw performance by more than $10^{-6}$ in the task's own units (a decrease for latency and BPB); Improving gives their percentage among all noninitial candidates. Each statistic is computed per run, averaged within each task--model combination, then averaged equally over the ten combinations.}
\label{tab:framing-behavior}
\end{table*}

\paragraph{Token overlap.} For final-program comparisons, we use Jaccard similarity between sets of consecutive Python token 5-grams after removing comments, whitespace, and docstrings. Across all 110 within-model pairs of nanoGPT final programs, mean overlap falls from 0.948 to 0.030 after removing each program's recorded initial code. Shared code can therefore dominate this measure; solution labels provide the comparison of methods below.

\paragraph{Solution categories.}
\label{sec:app-endpoint-semantics}
Each of the 286 final programs receives solution labels for its representation, core method, and stage structure (Appendix~\ref{sec:app-labels}), with alternatives kept when a program fits more than one category. Under the conservative reading in which any shared alternative counts as agreement, the final programs of the two models with the same harness and seed (33 pairs per task) share all three labels in at most 11 of 33 pairs on circle packing, 19 on Heilbronn, 7 on C$_2$, and 7 on TriMul. On nanoGPT, the categories are too coarse to separate training recipes, and we do not use them.

\paragraph{Similar scores and categories.} We take pairs of best programs from different harnesses under the same model whose scores differ by at most 1\% of their mean. On circle packing, 56 of 61 such pairs differ in at least one selected label, and at least 28 differ when any shared alternative counts as agreement. On C$_2$, the corresponding counts are 32 and 22 of 38.

\paragraph{Improvement paths.}
\label{sec:app-paths}
We report improvement-path comparisons for Heilbronn, C$_2$, and TriMul, where all improving source pairs are available. For each run, we divide each edit-category count by the number of improvements and compare the resulting frequency vectors by weighted Jaccard similarity. Identical category frequencies give a similarity of 1. Within the same configuration, mean similarity is 0.69, 0.69, and 0.60 on the three tasks, respectively, over 66 pairs per task. Between models with the same harness and run index, it is 0.60, 0.49, and 0.48 over 33 pairs per task. Pairs sharing a run are not independent.

\subsection{Run-to-Run Variation}
\label{sec:app-results-reliability}

Tables~\ref{tab:results-seeds} and~\ref{tab:results-seeds:gpu} report all 286 individual results, and Table~\ref{tab:app-mean-robustness} shows how the main comparisons change when means replace best-of-three.

\paragraph{Dependence of rankings on individual runs.} The analysis in Section~\ref{sec:results-mechanism} uses the three runs of each configuration on the first four tasks, eight task--model combinations with 55 harness pairs each. A pair's order can flip with the choice of runs if the best run of each harness beats the worst run of the other by more than $10^{-6}$, which holds for 267 of the 440 pairs. Of the 440 pairs, 172 are separated under the raw-score tolerance; one further pair can become tied but cannot reverse strictly. A harness can rank first for some choice of one run per harness if its best run is at least as good as the worst run of every other harness. When every harness keeps only the run with the same index, the leader, including ties, changes with different runs in all eight combinations, and on TriMul each index gives a different leader. Run indices only label repetitions and do not pair runs across harnesses in any other way.
\begin{table*}[tp]
\centering\small
\setlength{\tabcolsep}{3pt}
\begin{tabular*}{\textwidth}{@{\extracolsep{\fill}}lrrrrrr@{}}
\toprule
Harness & \multicolumn{3}{c}{Opus 4.6} & \multicolumn{3}{c}{Sonnet 4.5} \\
\cmidrule(lr){2-4}\cmidrule(l){5-7}
 & Seed 7 & Seed 42 & Seed 123 & Seed 7 & Seed 42 & Seed 123 \\
\midrule
\multicolumn{7}{l}{\textit{Circle}} \\
AdaEvolve & 2.631728 & 2.630730 & 2.635983 & 2.635983 & 2.635983 & 2.630845 \\
AI Scientist v2 & 2.630439 & 2.634292 & 2.635983 & 2.559643 & 2.535010 & 2.512880 \\
AIDE & 2.625478 & 2.626965 & 2.564658 & 2.385659 & 2.268615 & 2.447600 \\
AutoResearch FML & 2.612683 & 2.633776 & 2.626895 & 2.510200 & 2.379000 & 2.503107 \\
AutoResearch CLI & 2.635983 & 2.624513 & 2.635983 & 2.516000 & 2.358383 & 2.480920 \\
AutoScientists & 2.617320 & 2.635983 & 2.635983 & 2.005305 & 1.592552 & 2.318887 \\
Best-of-$N$ & 2.624663 & 2.620981 & 2.570689 & 2.500000 & 2.541421 & 2.500000 \\
GEPA & 2.635983 & 2.615611 & 2.589376 & 2.452246 & 2.312387 & 2.394650 \\
OpenEvolve & 2.611324 & 2.633663 & 2.635716 & 2.375500 & 2.493088 & 2.377553 \\
SCS & 2.596137 & 2.593951 & 2.616361 & 2.143687 & 2.372549 & 2.384600 \\
ShinkaEvolve & 2.635974 & 2.635983 & 2.635983 & 2.589956 & 2.628522 & 2.635983 \\
\midrule
\multicolumn{7}{l}{\textit{Heilbronn}} \\
AdaEvolve & 0.02867806 & 0.03081805 & 0.02877698 & 0.02730009 & 0.02841790 & 0.02723919 \\
AI Scientist v2 & 0.02960406 & 0.02962639 & 0.03088497 & 0.02776485 & 0.02621793 & 0.02651953 \\
AIDE & 0.02774423 & 0.03055259 & 0.03037707 & 0.02821581 & 0.02872733 & 0.02549095 \\
AutoResearch FML & 0.03075024 & 0.03074074 & 0.03018051 & 0.02927569 & 0.02669378 & 0.02659512 \\
AutoResearch CLI & 0.03093721 & 0.03049432 & 0.03093721 & 0.02132703 & 0.02373476 & 0.02899635 \\
AutoScientists & 0.03093721 & 0.03093477 & 0.03091328 & 0.02725154 & 0.02472173 & 0.02540609 \\
Best-of-$N$ & 0.02782003 & 0.02660541 & 0.02791288 & 0.02640649 & 0.02582397 & 0.02603717 \\
GEPA & 0.02291108 & 0.02960191 & 0.02852070 & 0.02827424 & 0.02575010 & 0.02270569 \\
OpenEvolve & 0.02830120 & 0.02809461 & 0.02866903 & 0.02693441 & 0.02426824 & 0.02857527 \\
SCS & 0.02852976 & 0.02808436 & 0.02775041 & 0.02728426 & 0.02826225 & 0.02811654 \\
ShinkaEvolve & 0.02960268 & 0.03017315 & 0.03020709 & 0.02932079 & 0.02983062 & 0.02737307 \\
\midrule
\multicolumn{7}{l}{\textit{C$_2$}} \\
AdaEvolve & 0.871153 & 0.879838 & 0.875533 & 0.890520 & 0.888092 & 0.897747 \\
AI Scientist v2 & 0.876324 & 0.878874 & 0.901392 & 0.902045 & 0.903085 & 0.911857 \\
AIDE & 0.871669 & 0.873479 & 0.866217 & 0.908062 & 0.911199 & 0.927892 \\
AutoResearch FML & 0.879425 & 0.869542 & 0.878174 & 0.915454 & 0.911038 & 0.925212 \\
AutoResearch CLI & 0.936708 & 0.918123 & 0.933126 & 0.921058 & 0.880752 & 0.902887 \\
AutoScientists & 0.889269 & 0.902696 & 0.935851 & 0.906376 & 0.902660 & 0.916199 \\
Best-of-$N$ & 0.866832 & 0.881106 & 0.879528 & 0.904211 & 0.911957 & 0.904965 \\
GEPA & 0.865910 & 0.868009 & 0.877918 & 0.888837 & 0.898209 & 0.895549 \\
OpenEvolve & 0.871284 & 0.893351 & 0.865511 & 0.892284 & 0.902302 & 0.900472 \\
SCS & 0.893542 & 0.871806 & 0.879088 & 0.915948 & 0.910789 & 0.907594 \\
ShinkaEvolve & 0.881221 & 0.879994 & 0.879112 & 0.929052 & 0.928219 & 0.921974 \\
\bottomrule
\end{tabular*}
\caption{Score of every individual run within \$60 on the mathematical tasks. The GPU tasks appear in Table~\ref{tab:results-seeds:gpu}.}
\label{tab:results-seeds}
\end{table*}

\begin{table*}[tp]
\centering\small
\setlength{\tabcolsep}{3pt}
\begin{tabular*}{\textwidth}{@{\extracolsep{\fill}}lrrrrrr@{}}
\toprule
Harness & \multicolumn{3}{c}{Opus 4.6} & \multicolumn{3}{c}{Sonnet 4.5} \\
\cmidrule(lr){2-4}\cmidrule(l){5-7}
 & Seed 7 & Seed 42 & Seed 123 & Seed 7 & Seed 42 & Seed 123 \\
\midrule
\multicolumn{7}{l}{\textit{TriMul ($\mu$s)}} \\
AdaEvolve & 4256 & 2194 & 4080 & 2180 & 2014 & 3033 \\
AI Scientist v2 & 4658 & 4554 & 3400 & 7353 & 7333 & 6647 \\
AIDE & 2142 & 2385 & 4139 & 2761 & 1814 & 1888 \\
AutoResearch FML & 2161 & 3547 & 1667 & 5582 & 2761 & 9121 \\
AutoResearch CLI & 1290 & 3044 & 2369 & 9195 & 6790 & 6614 \\
AutoScientists & 1138 & 3488 & 4435 & 8462 & 9273 & 6257 \\
Best-of-$N$ & 6895 & 4673 & 7495 & 7688 & 8040 & 6296 \\
GEPA & 5751 & 6157 & 6160 & 4356 & 2862 & 1761 \\
OpenEvolve & 6204 & 4114 & 5302 & 9749 & 4803 & 4605 \\
SCS & 3723 & 4615 & 4144 & 2770 & 2062 & 3573 \\
ShinkaEvolve & 3511 & 2584 & 2534 & 2564 & 3174 & 3844 \\
\midrule
\multicolumn{7}{l}{\textit{nanoGPT (BPB)}} \\
AdaEvolve & -- & 0.984181 & -- & -- & 0.987013 & -- \\
AI Scientist v2 & -- & 1.006526 & -- & -- & 0.992988 & -- \\
AIDE & -- & 0.986143 & -- & -- & 0.991321 & -- \\
AutoResearch FML & -- & 0.988436 & -- & -- & 0.985525 & -- \\
AutoResearch CLI & -- & 0.981900 & -- & -- & 0.993602 & -- \\
AutoScientists & -- & 0.991438 & -- & -- & 1.007965 & -- \\
Best-of-$N$ & -- & 1.007293 & -- & -- & 1.002225 & -- \\
GEPA & -- & 0.982206 & -- & -- & 0.981542 & -- \\
OpenEvolve & -- & 0.991183 & -- & -- & 0.989528 & -- \\
SCS & -- & 0.989525 & -- & -- & 1.008401 & -- \\
ShinkaEvolve & -- & 0.989631 & -- & -- & 1.002507 & -- \\
\bottomrule
\end{tabular*}
\caption{Score of every individual run within \$60 on the GPU tasks. nanoGPT has one run per configuration. The mathematical tasks appear in Table~\ref{tab:results-seeds}.}
\label{tab:results-seeds:gpu}
\end{table*}

\subsection{AutoResearch Case Study}
\label{sec:app-results-implementation}

With best-of-three scores, CLI beats FML on all five tasks with Opus and only on circle packing with Sonnet, and with mean scores on all five with Opus and none with Sonnet. Table~\ref{tab:results-implementation-comparison} compares the two at the largest candidate count reached by every run of both implementations. Nine of the ten task--model comparisons preserve their \$60 ordering at this count; TriMul with Sonnet reverses. The paid-request ratio divides the number of billed requests, including auxiliary calls, by the number of candidates within the same \$60. On C$_2$, the median number of requests per candidate is 6.48 for CLI and 1.76 for FML with Opus, and 2.13 and 1.80 with Sonnet. On C$_2$, CLI leads FML by 0.0573 with Opus and trails it by 0.0042 with Sonnet, and dropping any one run from each of the four configurations keeps CLI's lead with Opus larger than with Sonnet.
\begin{table*}[t]
\centering\small
\setlength{\tabcolsep}{3.5pt}
\begin{tabular*}{\textwidth}{@{\extracolsep{\fill}}llrrrr@{}}
\toprule
Task & Backbone & Raw at \$60 (FML/CLI) & Candidates (FML/CLI) & $K$ & Raw at $K$ (FML/CLI) \\
\midrule
Circle & Opus 4.6 & 2.633776/2.635983 & 90/171 & 86 & 2.633776/2.635983 \\
Circle & Sonnet 4.5 & 2.510200/2.516000 & 628/1318 & 534 & 2.510200/2.516000 \\
Heilbronn & Opus 4.6 & 0.03075024/0.03093721 & 108/65 & 42 & 0.03021161/0.03093721 \\
Heilbronn & Sonnet 4.5 & 0.02927569/0.02899635 & 590/1291 & 557 & 0.02927569/0.02899635 \\
C$_2$ & Opus 4.6 & 0.879425/0.936708 & 142/97 & 74 & 0.878174/0.933928 \\
C$_2$ & Sonnet 4.5 & 0.925212/0.921058 & 461/1300 & 333 & 0.925212/0.920623 \\
TriMul & Opus 4.6 & 1667/1290 & 302/85 & 50 & 2522/2369 \\
TriMul & Sonnet 4.5 & 2761/6614 & 653/106 & 101 & 8443/6614 \\
nanoGPT & Opus 4.6 & 0.988436/0.981900 & 319/144 & 144 & 0.988729/0.981900 \\
nanoGPT & Sonnet 4.5 & 0.985525/0.993602 & 599/108 & 108 & 0.985525/0.993602 \\
\bottomrule
\end{tabular*}
\caption{Comparison of FML and CLI. Evaluations are medians over runs, and scores are those of the best run. $K$ is the largest number of candidates that every run of both implementations completes within \$60. All ten task--model comparisons include every intended run. Nine preserve their \$60 ordering at $K$; TriMul with Sonnet reverses. Units follow Table~\ref{tab:results-common60}.}
\label{tab:results-implementation-comparison}
\end{table*}

\subsection{Measurement Notes}
\label{sec:app-measurement}

\paragraph{Small differences.} GPU latency and BPB vary between executions, so small score differences should be interpreted with care.

\paragraph{nanoGPT validation.} For SCS with Opus on nanoGPT, 33 candidates during search used a shorter validation prefix. The selected program, like all reported nanoGPT results, is scored on the full validation set.
\end{document}